\documentclass[final,5p,times,twocolumn,authoryear]{elsarticle}

\usepackage{amssymb}
\usepackage{amsmath}
\usepackage{booktabs}
\usepackage{float}
\usepackage{tabularx}
\usepackage{algorithm}
\usepackage{algorithmic}
\usepackage{soul, xcolor, color}
\usepackage{subfig}

\journal{Medical Image Analysis}

\begin{document}

\begin{frontmatter}
\title{Listwise Preference Optimization for Diffusion Model-based Limited-angle CT Reconstruction} %% Article title

\author[label1,label2]{Yu Shi}
\author[label1]{Wei Ding}
\author[label2]{Changsheng Fang}
\author[label2]{Shuyi Fan}
\author[label2]{Haodong Li}
\author[label2]{Li Zhou}
\author[label2]{Dayang Wang\corref{cor1}}\ead{dayang-wang@ieee.org}
%\author[label3]{Ge Wang}
\author[label2]{Hengyong Yu\corref{cor1}}\ead{hengyong-yu@ieee.org}
\cortext[cor1]{Corresponding authors.}
\affiliation[label1]{organization={School of Electrical Engineering and Automation, Suzhou University of Technology},
            city={Suzhou},
            postcode={215500},
            state={Jiangsu},
            country={China}}
\affiliation[label2]{organization={Department of Electrical and Computer Engineering, University of Massachusetts Lowell},
            city={Lowell},
            postcode={01854},
            state={MA},
            country={USA}}
%\affiliation[label3]{organization={Rensselaer Polytechnic Institute},
%            city={Troy},
%            postcode={12180},
%            state={NY},
%            country={USA}}

%% Abstract
\begin{abstract}
Limited-angle computed tomography (CT) reconstruction is severely ill-posed, and paired reference images are often unavailable for adapting pretrained reconstruction models to a target domain. We propose Listwise Policy Optimization with Forward-Process scores (LPO-FP), a diffusion post-training framework that does not require paired reconstruction targets. 
A fixed reward combines projection fidelity, candidate consensus in weakly observed frequency components, and frozen diffusion-prior consistency to define a preference distribution over candidate reconstructions.
Reference-relative denoising errors in forward-perturbed candidates define model-dependent scores, and a forward-KL listwise objective updates the diffusion model without differentiating through reconstruction or retaining reverse sampling trajectories. 
To regulate model drift, a frozen TAP-CT encoder guides adaptive reference regularization toward the pretrained predictor, while the same reward supports inference-time selection among candidates. 
We evaluate LPO-FP with unconditional DDS and measurement-conditioned DOLCE through dataset-specific post-training on CT-RATE, LIDC-IDRI, and NSCLC-Radiomics under simulated $90^\circ$ limited-angle acquisition. 
The complete pipeline improves all five evaluated image-quality metrics over the corresponding pretrained backbones, with mean peak signal-to-noise ratio (PSNR) gains of $0.70$--$3.13$~dB. In a matched analysis using the same eight-candidate selection protocol, post-training retains PSNR gains of $0.38$--$0.96$~dB, with all six patient-level paired bootstrap 95\% confidence intervals excluding zero. Ablations show that TAP-CT control improves mean PSNR over fixed-coefficient regularization in five of six backbone--dataset combinations, while disrupting candidate--reward correspondence through within-group shuffling worsens all five mean metrics relative to the full reward.
These findings support reconstruction-derived preferences as a means of adapting diffusion models to limited-angle CT without paired post-training targets.
\end{abstract}


% \begin{highlights}
% \end{highlights}

%% Keywords
\end{frontmatter}

\section{Introduction}
\label{sec:introduction}
High temporal resolution is essential for cardiac CT to capture rapidly moving anatomical structures and reduce motion artifacts. By reconstructing images from projections acquired over a restricted angular range, limited-angle CT can shorten the temporal acquisition window for a given gantry rotation speed, offering an approach for rapid cardiac imaging \citep{shi2026clinical}. However, this temporal advantage comes at the cost of incomplete angular sampling, which makes image reconstruction severely ill-conditioned. Missing angular measurements leave the directional image information poorly constrained, leading to streak artifacts, distorted boundaries, and loss of fine anatomical details \citep{liu2023dolce}. Importantly, agreement with the limited acquired projections alone cannot ensure the accuracy of structures associated with the unobserved directions, where reconstructions with similarly small measurement residuals may exhibit substantially different anatomical errors. Therefore, achieving reliable limited-angle CT (LACT) reconstruction requires prior information to recover poorly constrained image components while maintaining fidelity to the measured data.

Learning-based reconstruction methods have improved LACT image quality by learning reconstruction mappings or image priors from training data. Among these approaches, generative models learn image distributions that can serve as priors for reconstruction constrained by the acquired measurements. Diffusion-based approaches are particularly relevant because they integrate iterative image refinement with physics-based reconstruction. DOLCE combines conditional diffusion prior with data-consistency updates for limited-angle CT \citep{liu2023dolce}, and decomposed diffusion sampling (DDS) incorporates conjugate-gradient corrections into diffusion sampling for inverse problems \citep{chung2024dds}. Additional contextual information, including clinical metadata, can further enhance reconstruction when available \citep{chung2025contextmri,shi2026clinical}. These developments improve the use of prior information during reconstruction. Nevertheless, the conditions encountered at the time of deployment may differ from those represented during model development. Differences in anatomical content, reconstruction kernels, and noise characteristics can compromise the generalization of learned CT reconstruction and denoising methods \citep{song2023PINER,zeng2022Performance,TANG2024domain}.
When a pretrained diffusion model is deployed with fixed parameters, inference-time data-consistency updates improve agreement with the acquired measurements but do not adapt the learned image prior to the target distribution. This limitation motivates adapting pretrained diffusion models to the target reconstruction setting using data available at deployment.

Such post-training is challenging as paired reference images are difficult or infeasible to obtain in real-world scenarios. Supervised adaptation requires corresponding high-quality targets, whose acquisition can be incompatible with the constraints that motivate limited-angle imaging. Related work has explored measurement-driven test-time adaptation without paired reconstruction targets. Steerable conditional diffusion (SCD) optimizes low-rank adaptation parameters during reconstruction using the acquired measurements \citep{Barbano2025SCD}. Deep diffusion image prior (DDIP) further develops this direction by relating diffusion-model adaptation to the deep image prior \citep{Chung2024DDIP}. In these approaches, parameter adaptation is coupled to the reconstruction process. Our focus is reward-based post-training over a collection of target-domain measurements to obtain an adapted reconstruction policy for subsequent use. A central challenge is the limited informativeness of measurement-based feedback under severe angular incompleteness. Reconstructions with similar projection residuals may differ substantially in weakly observed image components, so improved measurement agreement alone does not establish their anatomical accuracy. 
This motivates a post-training framework that combines measurement consistency with complementary feedback on poorly observed image components, without requiring paired reference images.

Reward-based post-training provides a flexible mechanism for incorporating such complementary feedback into diffusion-model adaptation. Denoising diffusion policy optimization (DDPO) formulates stochastic denoising as a sequential decision process and updates the model using rewards assigned to its final outputs \citep{black2024ddpo}. Diffusion-DPO connects pairwise image preferences to model updates through denoising-error comparisons between the current model and a reference model \citep{Wallace2024CVPR}. For a given set of measurements, repeated stochastic reconstruction can generate multiple candidate images, providing a natural basis for group-based evaluation. In language-model post-training, listwise policy optimization (LPO) constructs reward-derived target distributions over sampled outputs and optimizes a distribution-matching objective \citep{qu2026listwise}. For diffusion models, Diffusion LAIR uses reference-relative denoising scores to learn jointly from groups of reward-scored images \citep{wang2026pairwise}. These developments motivate combining denoising-based model scoring with listwise preference matching for reconstruction. For limited-angle CT, a central challenge is to construct informative rewards that distinguish among reconstruction candidates without paired reference images while accounting for both measurement fidelity and image components poorly constrained by the acquisition.

Constructing reconstruction preferences requires accounting for both measured data and image components left poorly constrained by angular incompleteness. Measurement consistency directly evaluates agreement with the acquired projections, but provides limited feedback on weakly observed directional information, as illustrated by the missing-wedge interpretation of limited-angle tomography \citep{barutcu2021limited}. Variability among stochastic reconstructions motivates an auxiliary criterion based on candidate agreement in these components. Such agreement does not establish correctness, because different candidates may share the same prior-induced errors. A complementary criterion evaluates the stability of each completed candidate under forward perturbation and denoising with a frozen diffusion prior. Together with measurement fidelity, these criteria provide a fixed reward without paired target-domain reference images. Their limitations remain important: neither consensus nor prior compatibility guarantees recovery of the unknown patient-specific anatomy.

Preference quality and the stability of repeated optimization are distinct concerns. Even with a fixed reward, a listwise objective constrains relative candidate scores rather than the absolute deviation of the adapted denoiser from its pretrained reference. Task-agnostic pretraining of CT foundation models (TAP-CT) offers transferable CT representations \citep{veenboer2026tap}, but representation similarity to unpaired CT should not be equated with reconstruction accuracy. These considerations motivate investigating how CT foundation models can complement reconstruction-oriented rewards to support stable post-training without paired target-domain reference images.

In this work, we propose Listwise Policy Optimization with Forward-Process scores (LPO-FP) for post-training diffusion reconstruction models from target-domain measurements. 
For each measurement, a pre-update policy generates a group of data-consistent candidates. A fixed measurement- and diffusion-prior-based reward defines the desired preference distribution. Reference-relative denoising errors, evaluated on forward perturbations of the completed candidates, define the model-dependent list distribution. Forward-KL matching connects reconstruction preferences to parameter updates without storing or differentiating the reverse reconstruction trajectories. 
We further introduce TAP-CT-controlled reference regularization, using frozen CT representations to modulate regularization strength during post-training. The main contributions are summarized as follows:
\begin{description}
\item[1] We formulate diffusion-model post-training for limited-angle CT without paired target-domain reference images in the rewards or update losses, while explicitly retaining measurement-based data consistency during reconstruction.
\item[2] We formulate forward-KL listwise adaptation using reference-relative denoising scores computed from forward-perturbed reconstruction candidates. This formulation connects candidate-level rewards to model updates without requiring stored reverse sampling trajectories.
\item[3] We separate candidate preference construction from adaptive reference regularization. A fixed reconstruction reward defines the target preference distribution, whereas frozen TAP-CT representations adjust the strength of a noise-prediction penalty toward the pretrained reference.
\end{description}
The listwise post-training framework is evaluated on both DDS and DOLCE, with single-policy reconstruction separated from the gains and computational cost of Best-of-$G$ inference. Together, these contributions provide a route to adapting pretrained reconstruction models without requiring paired high-quality reference images during target-domain post-training.

The remainder of this paper is organized as follows. Section 2 describes the proposed post-training framework, including candidate generation, reward formulation, the listwise optimization objective, and TAP-controlled regularization. Section 3 presents the experimental setup and results. Section 4 discusses the findings and limitations, and Section 5 concludes the paper.

\section{Methods}
\subsection{Problem formulation and framework overview}
\label{sec2.1}
We consider the reconstruction of an unknown CT image from projections acquired over a restricted angular range. After logarithmic preprocessing, the measurement process is modeled as
\begin{equation}
    y=A_{\Omega}x+\nu,
\label{eq1}
\end{equation}
where $x\in\mathbb{R}^d$ denotes the unknown attenuation image, $y\in\mathbb{R}^m$ contains the acquired LACT projection measurements, $A_\Omega$ is the known forward projection operator associated with the acquisition geometry and angular range $\Omega$, and $\nu$ represents measurement noise. Limited angular coverage makes the reconstruction problem severely ill-conditioned. Although pretrained diffusion models provide useful image priors, their reconstruction performance may degrade when the target image distribution differs from that represented during pretraining. Our objective is to adapt a pretrained diffusion reconstruction model using a target-domain LACT measurement dataset $\mathcal{D}_\mathrm{tar}=\{y_n\}_{n=1}^N$. No paired high-quality reference images are used for reward evaluation or parameter updates during target-domain post-training.
% The framework combines feedback from the acquired measurements, agreement among reconstruction candidates, a frozen diffusion prior, and pretrained TAP-CT representations with an unpaired CT feature bank.

\begin{figure*}[!htb]
	\includegraphics
	[width=1.0\hsize]
	{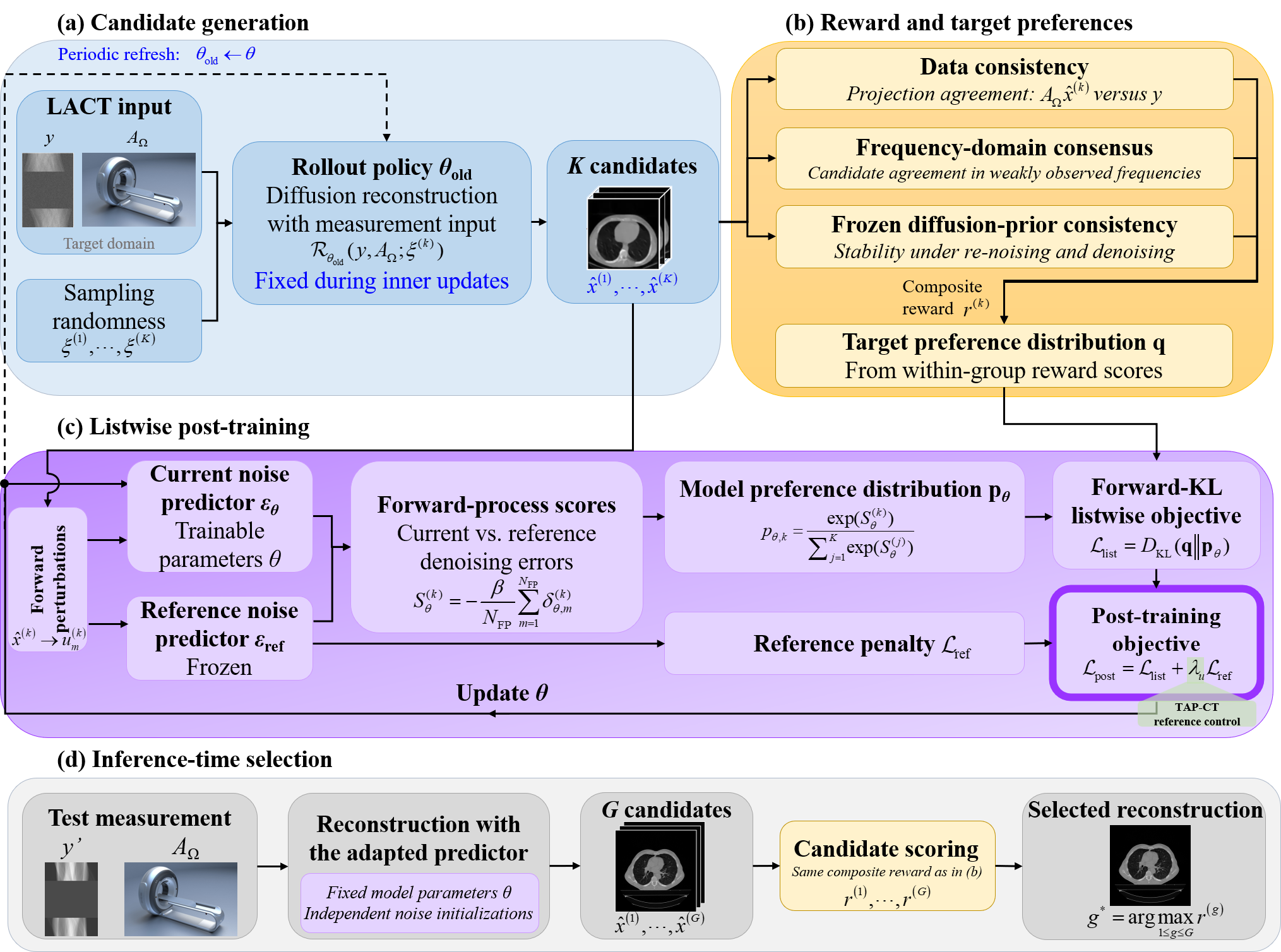}
	\caption{Overview of LPO-FP for limited-angle CT reconstruction. The composite reward defines candidate preferences during post-training (a--c) and selects a reconstruction at inference (d).}
	\label{Fig1}
\end{figure*}

Fig.~\ref{Fig1} summarizes the proposed framework, including candidate generation (a), reward construction (b), listwise post-training (c), and inference-time candidate selection (d). For each measurement, a pre-update snapshot of the current reconstruction model generates a group of candidate images. A fixed reward formulation combines measurement-domain data consistency, candidate consensus in weakly observed frequency components, and frozen diffusion-prior consistency. The resulting rewards define a target preference distribution over the candidate indices. To connect these preferences to model parameters, the completed candidates undergo forward diffusion perturbations and are evaluated using the current and frozen reference noise predictors. Reference-relative denoising scores define a model-dependent distribution over the same candidate indices, and a forward-KL listwise objective matches this distribution to the reward-derived target. The reference predictor remains fixed at the pretrained model, whereas the rollout snapshot is refreshed as adaptation proceeds.
Frozen TAP-CT representations further control the strength of a reference penalty in noise-prediction space. This penalty is optimized jointly with the listwise objective, with gradients propagated only through the current noise predictor. At inference, the model parameters remain fixed. For each new measurement, the same composite reward used to construct the training preferences scores a group of reconstructions generated from independent noise initializations. The highest-scoring reconstruction is returned.

\subsection{Stochastic reconstruction and candidate generation}
\label{sec2.2}
Let $\mathcal{R}_\theta$ denote a stochastic reconstruction procedure that integrates a diffusion model with optional conditioning input and measurement-based data-consistency operations. Its output is written as
\begin{equation}
    \hat{x}=\mathcal{R}_\theta(y,A_\Omega;\xi),
\end{equation}
where $\theta$ denotes the trainable diffusion model parameters and $\xi$ collects the random variables used during reconstruction. This notation separates the diffusion model from the complete reconstruction procedure. The proposed post-training framework accommodates different diffusion-based reconstruction approaches, whose underlying denoisers can be evaluated under the corresponding pretrained forward diffusion process.

For each target-domain measurement, a pre-update snapshot of the current reconstruction model, with parameters $\theta_\text{old}$, generates a group of $K$ candidate reconstructions:
\begin{equation}
\mathcal{C}(y)=\{\hat{x}^{(k)}=\mathcal{R}_{\theta_\text{old}}(y,A_\Omega;\xi^{(k)})\}_{k=1}^K.
\end{equation}
All candidates share the same measurements, acquisition geometry, sampling schedule, and reconstruction settings. The random inputs $\xi^{(k)}$ are sampled independently across candidates, providing a source of reconstruction variability under the same measurement constraints. A reverse sampler that is deterministic conditional on its initialization can also be used, with variability arising from different initial noise realizations. Any additional fixed conditioning inputs required by the diffusion model are shared within the group and omitted from the notation for brevity.

The rollout parameters $\theta_\text{old}$ are held fixed during candidate generation and the associated inner optimization steps. Once generated, the completed candidate images are evaluated using the rewards defined in Section \ref{sec2.3}. Their images and reward-derived target distribution remain fixed while the current parameters $\theta$ are optimized using the post-training objective described in Section \ref{sec2.4} and \ref{sec2.5}, without propagating gradients through candidate generation or reward computation. After each optimizer update, the rollout snapshot is refreshed through $\theta_{\mathrm{old}}\leftarrow\theta$ to generate candidate groups for the next batch, following the training schedule described in Section \ref{sec2.7}.

\subsection{Composite reward formulation}
\label{sec2.3}
The composite reward evaluates each completed reconstruction using three criteria: fidelity to the acquired projections, agreement with other candidates in weakly observed frequency components, and consistency with a frozen diffusion prior. For a candidate group $\mathcal{C}(y)=\{\hat{x}^{(k)}\}_{k=1}^K$, these components are denoted by $r_\text{dc}^{(k)}$, $r_\text{freq}^{(k)}$, and $r_\text{prior}^{(k)}$, respectively. The underlying scores are standardized within each candidate group and combined into a scalar reward, with higher values indicating stronger preference.

\subsubsection{Measurement-domain data consistency}
To evaluate fidelity to the acquired projections, we define the data-consistency reward as the negative relative projection residual:
\begin{equation}
    r_\text{dc}^{(k)}=-\frac{\|A_\Omega\hat{x}^{(k)}-y\|_2}{\max (\|y\|_2,\delta_\text{dc})},
\end{equation}
where $\delta_\text{dc}>0$ prevents division by zero. Normalization by the measurement norm reduces dependence on the overall projection magnitude. This reward favors candidates that agree with the observed data, but offers limited discrimination between reconstructions whose differences lie primarily in weakly observed image components.
\subsubsection{Missing-frequency candidate consensus}
Limited angular sampling leaves directional information incompletely observed, as described by the missing-wedge interpretation of limited-angle tomography \citep{barutcu2021limited}. We therefore introduce an auxiliary reward that evaluates agreement among stochastic candidates in the corresponding frequency region.

Let $\mathcal{F}$ denote the orthonormal discrete Fourier transform and let $w_\Omega(\omega)\in[0,1]$ be a prescribed frequency weighting associated with the acquisition geometry. Gabor functions provide joint localization in spatial position, spatial frequency, and orientation \citep{Daugman1985Garbor}. Motivated by the use of localized wave packets to analyze the X-ray transform \citep{Monard2023SIAM}, we employ synthetic Gabor probes to numerically calibrate $w_\Omega$. Each probe is forward-projected using the limited-angle and corresponding full-angular-range operators, and the ratio of their projection energies characterizes its relative measurement response. These responses are aggregated across probe locations, normalized, and interpolated onto the Fourier grid to obtain an empirical visibility map $V_\Omega(\omega)\in[0,1]$. We define $w_\Omega(\omega)=1-V_\Omega(\omega)$, so that larger weights emphasize frequency components with weaker relative measurement responses.
Define the candidate spectra and their group mean as
\begin{equation}
    F^{(k)}(\omega)=\mathcal{F}[\hat{x}^{(k)}](\omega),\quad\overline{F}(\omega)=\frac{1}{K}\sum_{j=1}^KF^{(j)}(\omega),
\end{equation}
where $K\geq3$ is required for the consensus reward to distinguish among candidates. The frequency-consensus reward is
\begin{equation}
    r_\text{freq}^{(k)}=-\frac{\sum_\omega w_\Omega(\omega)|F^{(k)}(\omega)-\overline{F}(\omega)|^2}{\max(\sum_\omega w_\Omega(\omega),1)}.
\end{equation}
This criterion favors candidates whose missing-frequency content is more consistent with the group. It compares complex Fourier coefficients and therefore accounts for both amplitude and phase differences. For acquisition geometries without a direct missing-wedge representation, this calibration $w_\Omega$ provides an empirical weighting of weakly observed frequency components rather than an exact projector onto the null space of $A_\Omega$.

The group mean is computed from the completed rollout candidates and remains fixed during the associated parameter update. Candidate agreement alone cannot establish anatomical accuracy, since multiple reconstructions may share the same prior-induced errors. The consensus reward is therefore combined with measurement fidelity and frozen diffusion-prior consistency.

\subsubsection{Frozen diffusion-prior consistency}
Candidate consensus evaluates agreement within the sampled group. To assess consistency with the frozen diffusion prior, we denoise a forward-perturbed version of each candidate and compare the resulting clean-image estimate with the original candidate.
Let $D_\phi(\cdot,\tau)$ denote the pretrained clean-image predictor at noise level $\tau$, with parameters $\phi$ held fixed throughout post-training. 
At a fixed noise level $\tau$, we draw $L$ independent Gaussian noise realizations and share each realization across all candidates in the group. For candidate $k$ and noise probe $\ell$, the perturbed image and its denoised estimate are
\begin{equation}
\label{eq7}
    u_{\tau,\ell}^{(k)}=\sqrt{\bar{\alpha}_\tau}\hat{x}^{(k)}+\sqrt{1-\bar{\alpha}_\tau}\eta_\ell,\quad\eta_\ell\sim\mathcal{N}(0,I),
\end{equation}
\begin{equation}
\label{eq8}
    \tilde{x}_\ell^{(k)}=D_\phi(u_{\tau,\ell}^{(k)},\tau),
\end{equation}
where $\bar{\alpha}_\tau$ is the cumulative signal-retention coefficient of the frozen model’s diffusion schedule.

We evaluate denoising self-consistency using a frequency-weighted correction energy. The prescribed nonnegative weight $a_\Omega(\omega)$ determines the relative contribution of each frequency component. Uniform weighting evaluates the correction across all frequencies equally, whereas nonuniform weighting can emphasize selected components, such as those with weaker measurement responses.
\begin{equation}
\label{eq9}
    r_\text{prior}^{(k)}= -\frac{1}{L}\sum_{\ell=1}^{L}
    \frac{\sum_{\omega} a_\Omega(\omega)\left|\mathcal{F}\!\left[\tilde{x}_\ell^{(k)}-\hat{x}^{(k)}\right](\omega)\right|^2}{
        \max\!\left(\sum_{\omega}a_\Omega(\omega),1\right)}.
\end{equation}
A lower frequency-weighted correction energy yields a higher reward, providing a self-consistency signal from the frozen diffusion prior. The reward is evaluated without paired reference images or gradient propagation through the frozen denoiser.

\subsubsection{Reward normalization and combination}
Accounting for differences in numerical scale, each of the reward components is standardized within the candidate group. For $j\in\{\mathrm{dc},\mathrm{freq},\mathrm{prior}\}$, let $\bar{r}_j$ and $\sigma_j$ denote the group mean and population standard deviation, respectively. We define
\begin{equation}
    \widetilde{r}_j^{(k)}=
    \begin{cases}
        \dfrac{r_j^{(k)}-\bar{r}_j}{\sigma_j},& \sigma_j>\delta_r,\\
        ~0,& \sigma_j\leq\delta_r,
    \end{cases}
\end{equation}
where $\delta_r>0$ suppresses normalization of numerically
negligible differences. The composite reward is 
\begin{equation}
r^{(k)}=\widetilde r_{\mathrm{dc}}^{(k)}+\lambda_{\mathrm{freq}}\widetilde r_{\mathrm{freq}}^{(k)}+\lambda_{\mathrm{prior}}\widetilde r_{\mathrm{prior}}^{(k)},
\end{equation}
where $\lambda_{\mathrm{freq}}$ and $\lambda_{\mathrm{prior}}$ control the relative contributions of candidate consensus and frozen diffusion-prior consistency, respectively. For each candidate group, all reward scores are computed once and held fixed during the associated parameter update.

\subsection{Listwise post-training with forward-process scores}
\label{sec2.4}
The composite rewards in Section~\ref{sec2.3} quantify preferences among completed reconstructions. We formulate LPO-FP, which combines these preferences with forward-KL distribution matching to adapt the reconstruction model. This formulation draws on denoising-based diffusion preference optimization and listwise target matching \citep{Wallace2024CVPR,qu2026listwise}.

For a candidate group $\mathcal{C}(y)$, let $r^{(k)}$ denote the composite reward of candidate $k$ defined in Section \ref{sec2.3}. We further standardize the composite rewards within each group:
\begin{equation}
    \hat r^{(k)}=\frac{r^{(k)}-\bar r}{\max(s_r,\eta_r)},
\end{equation}
where \[\bar r=\frac{1}{K}\sum_{j=1}^{K}r^{(j)},\quad s_r=\sqrt{\frac{1}{K}\sum_{j=1}^{K}\bigl(r^{(j)}-\bar r\bigr)^2},\]
and $\eta_r>0$ is a numerical floor. Component-wise standardization balances the reward scales before combination, whereas the above standardization controls the scale of the composite rewards used to construct the target distribution.
The target preference distribution is defined as
\begin{equation}
    q_k=\frac{\exp\left(\hat r^{(k)}/\tau_r\right)}
{\sum_{j=1}^{K}\exp\left(\hat r^{(j)}/\tau_r\right)},\quad \tau_r>0.
\end{equation}
The temperature $\tau_r$ controls the concentration of the target distribution, with smaller values concentrating probability on higher-reward candidates. The resulting target probabilities $q_k$ are held fixed during the associated parameter update.

To connect these preferences to model parameters, we compare the denoising errors of the current noise predictor $\epsilon_\theta$ with those of a frozen reference predictor $\epsilon_{\mathrm{ref}}$, a fixed copy of the pretrained noise predictor. Both predictors receive the same fixed conditioning inputs $c$ used by the underlying diffusion model during candidate generation, with $c=\varnothing$ for an unconditional prior. These inputs are omitted below for brevity.

At each optimization step, we draw $N_{\mathrm{FP}}$ timestep--noise pairs for each candidate group:
\begin{equation}
t_m\sim\mathcal U\{\mathcal T_{\mathrm{FP}}\},
\quad\varepsilon_m\sim\mathcal N(0,I),
\quad m=1,\ldots,N_{\mathrm{FP}},
\end{equation}
where $\mathcal T_{\mathrm{FP}}\subseteq\{1,\ldots,T\}$ is a prescribed set of forward timesteps and $T$ is the length of the pretrained diffusion schedule.
For candidate $k$, the corresponding forward-noised image is
\begin{equation}
    u_m^{(k)}=\sqrt{\bar\alpha_{t_m}}\,\hat{x}^{(k)}+\sqrt{1-\bar\alpha_{t_m}}\,\varepsilon_m.
\end{equation}
These perturbations use the input scaling and noise schedule of the pretrained diffusion model. We define the dimension-normalized denoising-error difference as
\begin{equation}
    \delta_{\theta,m}^{(k)}=\frac{1}{d}\left(\left\|\epsilon_\theta\big(u_m^{(k)},t_m\big)-\varepsilon_m\right\|_2^2-\left\|\epsilon_{\mathrm{ref}}\big(u_m^{(k)},t_m\big)-\varepsilon_m\right\|_2^2\right),
\end{equation}
where $d$ is the image dimension. The candidate-level score is
\begin{equation}
    S_{\theta}^{(k)}=-\frac{\beta}{N_{FP}}\sum_{m=1}^{N_{FP}}\delta_{\theta,m}^{(k)},\quad\beta>0.
\end{equation}
Here, $\beta$ scales the reference-relative denoising-error differences before the softmax, controlling the concentration of the model-dependent candidate distribution. All candidates in a group share the same pairs $(t_m,\varepsilon_m)$ to provide matched stochastic evaluations. The candidate images, sampled timesteps, and noise realizations are treated as constants during differentiation. Gradients are propagated only through the current noise predictor $\epsilon_\theta$.

Higher scores correspond to smaller denoising-error differences relative to the frozen reference, averaged over the sampled perturbations. The connection between diffusion variational objectives and weighted denoising losses motivates this construction \citep{wang2026pairwise}.
The denoising-error differences are averaged with equal weights over perturbations generated at timesteps sampled from $\mathcal T_{\mathrm{FP}}$. The resulting score $S_\theta^{(k)}$ is treated as a denoising-loss surrogate, rather than an exact log-likelihood ratio of the diffusion model or the reconstruction sampler.

Score evaluation uses forward perturbations of completed candidates and requires neither stored reverse trajectories nor evaluation of reverse-transition densities. Candidate generation can therefore use a reverse sampler that is deterministic conditional on its initialization, with different initial noise realizations providing candidate diversity.
% This separates the scoring procedure from the particular sampling algorithm used for reconstruction.

The scores define a model-dependent listwise distribution over the candidate indices:
\begin{equation}
    p_{\theta,k}=\frac{\exp\left(S_{\theta}^{(k)}\right)}{\sum_{j=1}^{K}\exp\left(S_{\theta}^{(j)}\right)}.
\end{equation}
When the current parameters coincide with the reference, all scores are zero and $p_{\theta,k}=1/K$. The reference predictor remains fixed throughout post-training, whereas the updated model parameters are used to generate candidate groups for the next batch. This separation between the reference and candidate-generation models is also used in online diffusion preference optimization \citep{Luo2026ICLR}.

For each candidate group and sampled set of forward perturbations, the forward-KL listwise objective is defined as
\begin{equation}
\mathcal{L}_{\mathrm{list}}(\theta;y)=D_{\mathrm{KL}}(\mathbf q\|\mathbf p_{\theta})
=\sum_{k=1}^{K}q_k\log\frac{q_k}{p_{\theta,k}}.
\end{equation}
Because $\mathbf{q}$ is fixed, minimizing this objective is equivalent to minimizing the cross-entropy $-\sum_k q_k\log p_{\theta,k}$. The score-level derivative is
\begin{equation}
    \frac{\partial\mathcal{L}_{\mathrm{list}}}{\partial S_{\theta}^{(k)}}=p_{\theta,k}-q_k,
\end{equation}
which gives the parameter gradient
\begin{equation}
    \nabla_\theta\mathcal{L}_{\mathrm{list}}=\frac{\beta}{N_\mathrm{FP}}\sum_{k=1}^{K}\left(q_k-p_{\theta,k}\right)\sum_{m=1}^{N_\mathrm{FP}}\nabla_\theta\,\delta_{\theta,m}^{(k)}.
\end{equation}
Candidates with $q_k>p_{\theta,k}$ 
%whose target probabilities exceed their current listwise probabilities 
contribute gradients that favor lower denoising errors, whereas those with $q_k<p_{\theta,k}$
% with excess listwise probability 
contribute gradients in the opposite direction. These contributions are combined through the shared model parameters.
Since $\sum_k(q_k-p_{\theta,k})=0$, the objective depends on relative score differences and is invariant to a common additive shift of all candidate scores. For a fixed candidate group and fixed perturbations, the listwise gradient vanishes when $\mathbf p_\theta=\mathbf q$.

For memory efficiency, this gradient is computed in two passes over the same forward perturbations. In the first pass, all scores and the coefficients $q_k-p_{\theta,k}$ are evaluated without gradient tracking. 
In the second pass, the denoising-error differences are recomputed sequentially for the same perturbations, and the gradients of $\beta/{N_{\mathrm{FP}}}\sum_{k}(q_k-p_{\theta,k})\,\delta_{\theta,m}^{(k)}$ are accumulated. 
Because both passes use identical perturbations and model parameters, with deterministic forward evaluations, the accumulated gradient equals that obtained by direct differentiation of the sampled listwise objective. A single optimizer step is taken after the listwise gradient contributions from all perturbations and candidate groups in the minibatch, together with the reference-regularization gradient, have been accumulated. At the next update, fresh perturbations are drawn and the coefficients are recomputed.

The frozen reference provides a fixed baseline for evaluating changes in denoising performance. 
However, the listwise objective constrains relative candidate scores and does not directly penalize discrepancies between the current and reference noise predictions. It also does not impose an explicit KL constraint on the full distribution of reconstructed images. To regulate model drift, an explicit reference penalty is introduced in Section~\ref{sec2.5}, together with its TAP-CT-controlled regularization strength and the resulting post-training objective.
% The composite rewards define a target preference distribution $\mathbf q$ over the candidates, which remains fixed during the associated model updates. To connect these preferences to the model parameters, LPO-FP applies forward diffusion perturbations to the completed candidates and compares the denoising errors of the current noise predictor with those of a frozen pretrained reference on the same perturbed inputs. These reference-relative scores define a model-dependent distribution $\mathbf p_{\theta}$ over the candidate indices. A forward-KL listwise objective matches this distribution to the reward-derived target distribution, with gradients propagated only through the current noise predictor.
% The candidate-generation model is periodically refreshed from the current model. Candidate generation and policy optimization are alternated according to the training schedule.

\subsection{TAP-CT-controlled reference regularization}
\label{sec2.5}
We introduce an explicit penalty on discrepancies between the current and frozen reference noise predictions. For the same forward-perturbed training candidates used in Section~\ref{sec2.4}, the reference penalty is defined as
\begin{equation}
    \mathcal{L}_{\mathrm{ref}}(\theta;y)=
    \frac{1}{K N_{\mathrm{FP}} d}
    \sum_{k=1}^{K}\sum_{m=1}^{N_{\mathrm{FP}}}
    \left\|\epsilon_\theta(u_m^{(k)},t_m)-\epsilon_{\mathrm{ref}}(u_m^{(k)},t_m)\right\|_2^2,
\end{equation}
where $d$ denotes the image dimension, as in Section~\ref{sec2.4}. Both predictors receive the same conditioning inputs, omitted here for brevity.
This penalty discourages deviations from the pretrained predictor on the sampled inputs. Its strength is adjusted using representation-based feedback from a frozen TAP-CT encoder, as described below.

A fixed set of $N_{\mathrm{p}}$ probe measurements is selected from the target-domain measurement dataset $\mathcal{D}_{\mathrm{tar}}$, with $H$ fixed reconstruction initializations per measurement.
For each measurement--initialization pair, the current-model
reconstruction at monitoring round $j$ and its pretrained
reference counterpart are denoted by
\begin{equation}
\label{eq:paired_probes}
    x_{i,h}^{(j)}=\mathcal{R}_{\theta_j}(y_i,A_\Omega;\xi_{i,h}),\qquad 
    x_{i,h}^{\mathrm{ref}}=\mathcal{R}_{\mathrm{ref}}(y_i,A_\Omega;\xi_{i,h}),
\end{equation}
where $\xi_{i,h}$ denotes the $h$th fixed reconstruction initialization for probe measurement $y_i$, $\theta_j$ denotes the current parameters at monitoring round $j$, and $\mathcal{R}_{\mathrm{ref}}$ denotes reconstruction using the frozen pretrained model. Both models use the same reconstruction settings.
The reference reconstructions are computed once and cached, whereas the current-model reconstructions are regenerated at each monitoring round.

The paired reconstructions are evaluated using the frozen TAP-CT encoder and a fixed bank of unpaired source-domain CT images $\mathcal{V}=\{v_b\}_{b=1}^{N_{\mathrm{b}}}$.
For each probe measurement $y_i$ at monitoring round $j$, a retrieval descriptor is obtained by averaging the descriptors of its current and reference reconstructions over all $H$ initializations.
These descriptors summarize spatial intensity, foreground occupancy, and global intensity statistics. After component-wise standardization using bank statistics, the indices of the $M$ nearest bank images under Euclidean distance define a shared retrieval neighborhood $\mathcal{N}_{i,j}$.

Let $f_{\psi,\ell,p}(x)$ denote the unit-normalized TAP-CT feature at layer $\ell$ and token position $p$, with encoder parameters $\psi$ held fixed. The representation compatibility score is defined as
\begin{equation}
\label{eq:tap_compatibility}
    C_\psi(x;\mathcal{N})=\sum_{\ell\in\mathcal{L}_{\mathrm{TAP}}}\frac{\omega_\ell}{PJ}\sum_{p=1}^{P}\sum_{b\in\mathcal{J}_{\ell,p}(x;\mathcal{N})}f_{\psi,\ell,p}(x)^\top f_{\psi,\ell,p}(v_b),
\end{equation}
where $\mathcal{L}_{\mathrm{TAP}}$ contains the selected encoder layers, $\omega_\ell$ are fixed nonnegative layer weights, and $P$ is the number of patch tokens.
The set $\mathcal{J}_{\ell,p}(x;\mathcal{N})$ contains the indices of the $J$ bank images within $\mathcal{N}$ with the highest cosine similarities at the same token position, where $1\leq J\leq M\leq N_{\mathrm{b}}$.
At each monitoring round, the neighborhood is recomputed, and both current and cached reference reconstructions are scored against this shared neighborhood.

The monitoring signal is defined as the mean paired score gain:
\begin{equation}
\label{eq:tap_gain}
    g_j=\frac{1}{N_{\mathrm{p}}H}
    \sum_{i=1}^{N_{\mathrm{p}}}\sum_{h=1}^{H}
    \left[C_\psi(x_{i,h}^{(j)};\mathcal{N}_{i,j})-C_\psi(x_{i,h}^{\mathrm{ref}};\mathcal{N}_{i,j})\right].
\end{equation}
A positive gain indicates greater average representation compatibility with the bank relative to the pretrained reference reconstructions. The raw score differences are averaged without within-group standardization.

The regularization strength is adjusted according to the relative decline in the monitored gain. Let $m_j$ denote the running maximum of the observed gains, until the first activation ($\lambda_j>0$), after which it remains fixed.
For $m_j>0$, define $\rho_j=(m_j-g_j)/m_j$ and
\begin{equation}
    \lambda_j=\lambda_{\max}\operatorname{clip}\left(
        \frac{\rho_j-\rho_{\mathrm{on}}}{\rho_{\mathrm{full}}-\rho_{\mathrm{on}}},0,1
    \right),
\end{equation}
where $0\leq\rho_{\mathrm{on}}<\rho_{\mathrm{full}}$ specify the onset and saturation thresholds, $\lambda_{\max}$ is the maximum regularization strength, and $\operatorname{clip}(z,0,1)=\min\{\max(z,0),1\}$. The coefficient is recomputed at each monitoring round and is set to zero when $m_j\leq0$.

Let $\lambda_u$ denote the coefficient from the latest monitoring round available at optimization step $u$, with $\lambda_u=0$ before monitoring begins. For a measurement $y$, the post-training objective is
\begin{equation}
\label{eq:post_objective}
    \mathcal{L}_{\mathrm{post}}(\theta;y)=
    \mathcal{L}_{\mathrm{list}}(\theta;y)+\lambda_u\mathcal{L}_{\mathrm{ref}}(\theta;y).
\end{equation}
This objective is averaged over measurements in each minibatch. The coefficient $\lambda_u$ is shared across the minibatch and held fixed until the next monitoring round. TAP-CT affects optimization through $\lambda_u$, while $\mathcal{L}_{\mathrm{ref}}$ is evaluated on the forward-perturbed training candidates.
Gradients propagate only through $\epsilon_\theta$, with no differentiation through probe reconstruction, bank retrieval, or TAP-CT scoring.
The monitoring schedule, hyperparameters, and backbone-specific configurations are specified in Section~\ref{sec2.7}.

\subsection{Inference-time candidate selection}
\label{sec:inference_selection}
After post-training, the adapted model parameters $\theta$ remain fixed during reconstruction. We consider two inference protocols: single-sample inference and Best-of-$G$ candidate selection.
For a measurement $y$, the reconstruction operator $\mathcal{R}_\theta$ incorporates the backbone-specific conditioning, the prescribed predictor-switching schedule, and the data-consistency operations. An inference candidate group is generated as
\begin{equation}
\begin{aligned}
\mathcal{C}_G(y) &= \left\{\hat{x}^{(g)}\right\}_{g=1}^{G}, \\
\hat{x}^{(g)} &= \mathcal{R}_{\theta}\left(y,A_{\Omega};\xi^{(g)}\right),\qquad g=1,\ldots,G, \\
\xi^{(g)}&\overset{\mathrm{i.i.d.}}{\sim} \mathcal{N}(0,I).
\end{aligned}
\label{eq:inference_candidates}
\end{equation}
All candidates share the same measurement, acquisition geometry, conditioning inputs, and reconstruction settings; diversity arises from their independent Gaussian initializations. Here, $G$ denotes the inference candidate budget, distinct from the training candidate count $K$. Single-sample inference generates one reconstruction and returns it directly, without reward evaluation or candidate selection.

For Best-of-$G$ inference, the completed candidates are scored using the composite reward defined in Section~\ref{sec2.3}. The frequency-consensus center and within-group standardization statistics are computed over the inference candidate group $\mathcal{C}_G(y)$, while the reward coefficients and frozen DDS reward critic remain unchanged. Thus, each reward $r^{(g)}$ depends on both the individual reconstruction and its candidate group. The final reconstruction is the candidate with the highest composite reward:
\begin{equation}
\begin{aligned}
g^\star &= \operatorname*{arg\,max}_{g\in\{1,\ldots,G\}} r^{(g)}, \\
\hat{x}_{\mathrm{out}}&= \hat{x}^{(g^\star)}.
\end{aligned}
\end{equation}
Reference CT images are used only for performance evaluation and do not enter candidate scoring or selection. TAP-CT remains confined to post-training monitoring and does not contribute to the inference-time selection score.

Both protocols use the same adapted checkpoint and require no further parameter updates. Best-of-$G$ requires $G$ reconstruction trajectories together with reward evaluation, whereas single-sample inference requires one trajectory. We report their reconstruction performance separately. The inference candidate budget, sampler configuration, and predictor-switching window are specified in Section~\ref{sec2.7}.

\subsection{Training and inference procedures}
\label{sec2.7}
\subsubsection{Backbone pretraining and initialization}
We evaluate LPO-FP using DDS and DOLCE as reconstruction backbones. DDS employs an unconditional diffusion prior, whereas DOLCE uses a measurement-conditioned noise predictor. Both backbones use an input resolution of $256\times256$ and an original diffusion grid of $T=1000$ timesteps. The checkpoint sources, pretraining datasets, effective batch sizes, and optimization update counts are specified in Table~\ref{tab:pretraining}. For each backbone, the pretrained baseline and its adapted counterpart share the same initial checkpoint. A separate copy is kept frozen throughout post-training and serves as the reference predictor for forward-process scoring and explicit reference regularization. The pretrained DDS model also serves as the frozen diffusion reward critic for both backbones.

\begin{table}[t]
\centering
\small
\caption{Pretraining of the reconstruction backbones. Both were trained in-house on a subset of the CT-RATE training split; no patient used for post-training or evaluation appears in it.}
\label{tab:pretraining}
\begin{tabular}{@{}p{0.19\linewidth}p{0.385\linewidth}p{0.385\linewidth}@{}}
\toprule
 & DDS & DOLCE \\
\midrule
Checkpoint source & Trained from random initialization; EMA weights at the end of the final stage & Trained from random initialization; weights at the end of the final stage \\
Pretraining data & 46{,}250 axial slices from 3{,}595 scans of 859 patients & 46{,}250 axial slices from 3{,}595 scans of 859 patients\\
Resolution & $256\times256$ & $256\times256$ \\
Effective batch size & 12 ($6\times2$ accumulation) & 4 ($2\times2$ accumulation) \\
Optimizer updates & 310{,}000 & 120{,}000 \\
Learning rate (Adam) & $10^{-4}$, 5k warm-up, linear decay ($7.3\times10^{-5}$ at 300k); then $10^{-5}$ & $2\times10^{-5}$ \\
Condition dropout & 1.0 (unconditional) & 0 (conditional) \\
Training loss & $\epsilon$-MSE & $\epsilon$-MSE $+ 0.5\,\lVert \hat{x}_0 - x_0\rVert_1$ \\
\bottomrule
\end{tabular}
\end{table}

\subsubsection{Data and trainable parameters}
Post-training and evaluation are performed separately on CT-RATE \citep{hamamci2026generalist}, LIDC \citep{Armato2011LIDC,Armato2015LIDCData}, and NSCLC-Radiomics \citep{Aerts2014Radiomics,Aerts2014NSCLCRadiomicsData}. For each dataset, 1,000 CT slices from 100 patients are used for post-training, and 400 slices from a separate cohort of 50 patients are reserved for testing. Patients are partitioned before slice selection, with no patient overlap between the post-training and test sets. For each backbone, a separate model is initialized from the same pretrained checkpoint and adapted using only the post-training partition of the corresponding dataset. Each resulting model is evaluated on the test partition of that dataset.

Limited-angle projections are simulated from the CT slices using a fan-beam geometry with an angular coverage of $90^\circ$. During post-training, the corresponding CT images are used to generate LACT measurements, but are not supplied as targets for reward computation, preference construction, or parameter-update losses.

Post-training updates only low-rank adaptation (LoRA) parameters in the decoder, with rank $r=8$ and scaling coefficient $\alpha_{\mathrm{LoRA}}=8$. The remaining backbone parameters, pretrained reference predictors, diffusion reward critic, TAP-CT encoder, and feature bank remain fixed.

\subsubsection{Post-training schedule and candidate generation}
Within each dataset-specific run, each update samples four patients uniformly from the post-training partition and one slice from each selected patient. A list of $K=8$ candidate reconstructions is constructed for each measurement. Candidate generation uses a 100-step DDIM sampler with $\eta=0$, with variation introduced through the initial Gaussian noise. For both backbones, the first 50 reverse updates use the frozen pretrained predictor, whereas the final 50 use the same backbone with the current adapter enabled. Adapter parameters are held fixed at their pre-update values throughout candidate generation.

Completed candidates, their rewards, and the resulting preference targets are detached and held fixed during the associated optimization update. Forward-process scores are estimated from reference-relative denoising errors averaged over $N_{\mathrm{FP}}=4$ timestep–noise pairs. Each pair consists of a timestep sampled uniformly from the lower-noise half of the original diffusion grid, $t\in\{0,\ldots,T/2-1\}$, with $T=1000$, and a standard Gaussian noise realization. The same perturbations are shared across all candidates within a group and reused when scores are recomputed for gradient accumulation. Gradients are propagated only through the trainable predictor, without differentiating candidate generation, reward computation, or the data-consistency solver.

Gradient contributions from all four measurement groups are accumulated before a single AdamW update. Each backbone is optimized for 200 updates on each dataset. The learning rates are $3\times10^{-4}$ for DDS and $10^{-4}$ for DOLCE, with zero weight decay and a gradient-norm limit of 1. After each update, the rollout snapshot is refreshed from the updated model, and new candidates are generated for the next batch. Stopping and model-selection criteria are fixed before final test evaluation, without using test data.

\subsubsection{Reward and reference-regularization settings}
% The candidate reward combines measurement fidelity, agreement in weakly observed frequency components, and consistency with a frozen diffusion prior, following the definitions in Section~\ref{sec2.3}. The pretrained DDS model serves as the frozen reward critic for both backbones, whereas the reference predictor used for forward-process scoring and reference regularization is the pretrained model of the corresponding backbone. 
The candidate reward follows the definitions in Section~\ref{sec2.3}. The reward coefficients and perturbation settings, together with the preference temperature and forward-process score scale, are summarized in Table~\ref{tab:reward_settings}.
These parameters are held fixed throughout each post-training run. The reward-critic perturbations are specified independently of the timestep sampling used for forward-process optimization.

Both DDS and DOLCE use TAP-CT-controlled reference regularization with a shared, fixed bank $\mathcal V$ containing $N_b=2048$ unpaired full-view CT slices sampled from the CT-RATE subset used for backbone pretraining. The bank and TAP-CT encoder remain frozen throughout post-training. 
Representation scoring uses $P=196$ unit-normalized patch tokens from layers $\ell\in\{3,6\}$, with layer weights of 1 and 0.5, respectively. 
For each probe measurement $i$ at monitoring round $j$, the current and pretrained reconstructions are evaluated against a common neighborhood $\mathcal N_{i,j}$ comprising $M=64$ retrieved bank images.
The representation score $C_\psi(x;\mathcal N_{i,j})$ averages the top $J=5$ same-position cosine similarities at each patch position before spatial averaging and weighted aggregation across layers.

For each backbone and dataset-specific run, $N_{\mathrm p}=8$ probe measurements, each corresponding to one CT slice, are selected from the corresponding post-training partition and held fixed throughout post-training. Each probe measurement is paired with $H=2$ fixed Gaussian initializations. At each monitoring round, current and pretrained reconstructions are compared using matched measurements, initializations, and sampler settings. The mean paired TAP-CT score difference over these $N_{\mathrm p}H=16$ comparisons provides the monitoring signal used to adjust the reference-regularization coefficient according to Section~\ref{sec2.5}. The regularization loss is evaluated separately on the forward-perturbed training candidates, penalizing noise-prediction differences between the current predictor and its frozen pretrained reference. Monitoring is performed without gradient propagation, while the regularization loss is differentiated through the current predictor. TAP-CT scores are excluded from candidate rewards and preference targets.

\begin{table}[t]
\centering
\caption{Reward and forward-process scoring parameters shared by DDS and DOLCE.}
\label{tab:reward_settings}
\small
\renewcommand{\arraystretch}{1.15}
\setlength{\tabcolsep}{5pt}

\begin{tabularx}{\linewidth}{
    @{}>{\raggedright\arraybackslash}X
    >{\centering\arraybackslash}p{0.20\linewidth}@{}
}
\toprule
Setting & Value \\
\midrule
Frequency-consensus weight, $\lambda_{\mathrm{freq}}$
    & 0.25 \\
Diffusion-prior weight, $\lambda_{\mathrm{prior}}$
    & 0.25 \\
Prior frequency weighting, $a_\Omega(\omega)$
    & $1$ (uniform) \\
Preference temperature, $\tau_r$
    & 1 \\
Forward-process score scale, $\beta$
    & 2500 \\
Reward-critic perturbation timestep, $t_{\mathrm{pr}}$
    & 20 \\
Noise realizations for reward-critic evaluation, $L$
    & 2 \\
\bottomrule
\end{tabularx}

\par\smallskip
\begin{minipage}{\linewidth}
\footnotesize
The reward-critic timestep is specified on the original 1000-step
diffusion grid with zero-based indices $\{0,\ldots,999\}$.
The measurement-fidelity, frequency-consensus, and diffusion-prior reward components are each standardized within the candidate group before weighted combination.
\end{minipage}
\end{table}

\subsubsection{Inference settings}
For both DDS and DOLCE, LPO-FP reconstruction uses a 100-step DDIM sampler with $\eta=0$ on the original diffusion grid of $T=1000$ timesteps. The first 50 reverse updates use the frozen pretrained predictor, whereas the final 50 use the corresponding predictor with the learned adapter enabled. All model parameters remain fixed during inference. The acquisition geometry and backbone-specific data-consistency procedures follow the descriptions above.

We evaluate both single-sample inference and Best-of-$G$ candidate selection. In each inference trial, single-sample inference generates one reconstruction from a Gaussian initialization, whereas Best-of-$G$ generates $G=8$ candidates from independent Gaussian initializations for the same measurement. All candidates use the same sampler configuration and predictor-switching window. One candidate is then selected according to the reward-based criterion in Section~\ref{sec2.3}. The inference candidate budget $G$ is specified independently of the post-training candidate count $K$.

\subsubsection{Comparison methods and metrics}
We compare LPO-FP with analytical, iterative, supervised, and diffusion-based reconstruction methods, together with alternative post-training strategies. Filtered backprojection (FBP) provides an analytical baseline using the limited-angle measurements. ADMM-TV provides an iterative baseline that combines a projection-domain data-fidelity term with total-variation regularization, with the resulting optimization problem solved using the alternating direction method of multipliers \citep{ramani2012splitting}. FBPConvNet \citep{jin2017deep} serves as a supervised image-domain baseline, using a convolutional neural network to map FBP reconstructions to the corresponding reference CT images.

The pretrained DDS and DOLCE models provide the diffusion-based baselines. DDS \citep{chung2024dds} combines an unconditional diffusion prior with data-consistency updates during reconstruction, whereas DOLCE \citep{liu2023dolce} uses a measurement-conditioned diffusion predictor together with explicit measurement-fidelity enforcement. Both baselines use the in-house pretrained checkpoints described above, with their parameters fixed throughout reconstruction and without dataset-specific post-training. These pretrained models also serve as the respective initialization points for the post-training comparisons.

We implement a group-relative variant of denoising diffusion policy optimization (DDPO) \citep{black2024ddpo}, denoted GR-DDPO. Advantages are computed by standardizing candidate rewards within each measurement-specific group, following the group-relative formulation of GRPO \citep{shao2024deepseekmath}. GR-DDPO is evaluated with both DDS and DOLCE and provides a policy-gradient baseline for comparison with LPO-FP.

Supervised post-training is also evaluated for both backbones. Each pretrained predictor is fine-tuned using paired limited-angle measurements and their corresponding reference CT images. This baseline incorporates reference-image information into the training objective and enables comparison with adaptation using paired supervision. In LPO-FP, the reference CT images associated with the post-training measurements are not supplied as targets for reward computation, preference construction, or parameter-update losses.

Reconstruction quality is assessed against the corresponding reference CT images using five metrics: peak signal-to-noise ratio (PSNR), structural similarity index (SSIM), mean absolute error (MAE), learned perceptual image patch similarity (LPIPS) \citep{zhang2018unreasonable}, and high-frequency error norm (HFEN) \citep{ravishankar2011mr}. PSNR and MAE characterize pixelwise reconstruction fidelity, SSIM measures structural similarity, LPIPS evaluates discrepancies in learned perceptual features, and HFEN quantifies reconstruction error after high-frequency filtering. Higher PSNR and SSIM and lower MAE, LPIPS, and HFEN indicate better performance.

\section{Results}
\label{sec:results}
\subsection{Reconstruction performance across datasets}
\label{sec:results_main}

\subsubsection{Quantitative comparison}
% Compare all methods on CT-RATE, LIDC, and NSCLC-Radiomics.
% Report PSNR, SSIM, MAE, LPIPS, and HFEN.
Table~\ref{tab:main_results} summarizes reconstruction performance under the $90^\circ$ limited-angle setting on CT-RATE, LIDC-IDRI, and NSCLC-Radiomics, with values reported as means and standard deviations across patients. Patient-level bootstrap 95\% confidence intervals for the mean metric values are provided in Table~\ref{tab:mean_metric_ci} in the Appendix. 
Here, LPO-FP denotes the full reconstruction pipeline, including Best-of-$G$ inference-time candidate selection. LPO-FP improves both pretrained backbones across all five metrics on all three datasets. Especially, the PSNR gains are approximately 3.13, 1.93, and 1.61 dB for DDS and 1.40, 0.73, and 0.70 dB for DOLCE on CT-RATE, LIDC-IDRI, and NSCLC-Radiomics, respectively.
Patient-level paired bootstrap comparisons support these improvements over the respective pretrained backbones, with the 95\% confidence intervals for the paired differences excluding zero in the direction of improvement for all five metrics. These results demonstrate consistent gains from the complete LPO-FP pipeline for both unconditional and measurement-conditioned diffusion backbones.

Compared with alternative post-training methods and supervised post-training configurations, LPO-FP achieves better mean values across all five metrics for both backbones on every dataset. Relative to supervised post-training, the PSNR gains range from 1.35 to 2.70 dB for DDS and from 0.23 to 0.47 dB for DOLCE. The corresponding absolute reductions in mean LPIPS range from 0.0022 to 0.0076 for DDS and from 0.0014 to 0.0023 for DOLCE. These comparisons reflect the performance of the complete pipeline, including the additional inference cost of generating and scoring multiple candidates. The contributions of post-training and candidate selection are examined separately in the ablation experiments.

Among all evaluated methods, LPO-FP with DDS achieves the best mean values across all five metrics on CT-RATE, including a PSNR of 31.78 dB and an LPIPS of 0.0277. On LIDC-IDRI, LPO-FP with DOLCE achieves the highest mean PSNR and SSIM and the lowest mean MAE and HFEN, with values of 28.65 dB, 0.8869, 0.0177, and 0.4590, respectively, while LPO-FP with DDS achieves the lowest mean LPIPS at 0.0464. On NSCLC-Radiomics, LPO-FP with DOLCE achieves the best mean values across all five metrics, including a PSNR of 29.22 dB and an SSIM of 0.8725.

% The comparison with supervised post-training depends on the dataset and metric for DOLCE. Among methods evaluated without Best-of-$G$ selection, supervised post-training with DOLCE achieves the highest mean PSNR on all three datasets. LPO-FP with DOLCE achieves higher mean SSIM than its supervised counterpart on every dataset. On CT-RATE and NSCLC-Radiomics, LPO-FP also yields lower MAE and LPIPS, whereas supervised post-training yields lower HFEN. On LIDC-IDRI, supervised post-training achieves lower MAE and LPIPS, while LPO-FP achieves lower HFEN. Across all methods evaluated without Best-of-$G$ selection, LPO-FP with DOLCE retains the lowest mean MAE on CT-RATE and NSCLC-Radiomics, whereas supervised post-training with DOLCE achieves the lowest mean MAE on LIDC-IDRI. LPO-FP with DDS achieves the lowest mean LPIPS on CT-RATE and LIDC-IDRI, and the DOLCE variant achieves the lowest mean LPIPS on NSCLC-Radiomics. FBPConvNet retains the lowest mean HFEN on CT-RATE.

\begin{table*}[!tp]
\centering
\caption{Quantitative reconstruction performance across three datasets. Values are reported as means $\pm$ standard deviations across patients, with the best mean value for each metric within each dataset highlighted in bold. All LPO-FP configurations use TAP-CT-controlled reference regularization.}
\label{tab:main_results}

\small
\renewcommand{\arraystretch}{1.1}
\setlength{\tabcolsep}{5pt}

\begin{tabular*}{\textwidth}{
    @{\extracolsep{\fill}}lccccc@{}
}
\toprule
Method & PSNR (dB) $\uparrow$ & SSIM $\uparrow$ & MAE $\downarrow$ & LPIPS $\downarrow$ & HFEN $\downarrow$ \\
\midrule
\multicolumn{6}{@{}l}{\textit{CT-RATE}} \\
FBP & 11.41$\pm$1.11 & 0.4080$\pm$0.0893 & 0.2286$\pm$0.0343 & 0.4281$\pm$0.0409 & 0.7500$\pm$0.0294 \\
ADMM-TV & 22.31$\pm$2.06 & 0.7107$\pm$0.0555 & 0.0470$\pm$0.0142 & 0.2473$\pm$0.0381 & 0.7417$\pm$0.0295 \\
FBPConvNet & 30.76$\pm$2.24 & 0.9060$\pm$0.0316 & 0.0147$\pm$0.0039 & 0.0463$\pm$0.0247 & 0.3806$\pm$0.1036 \\
DDS & 28.65$\pm$2.32 & 0.8883$\pm$0.0295 & 0.0162$\pm$0.0042 & 0.0354$\pm$0.0129 & 0.5367$\pm$0.1090 \\
DOLCE & 30.17$\pm$1.81 & 0.9161$\pm$0.0222 & 0.0136$\pm$0.0030 & 0.0397$\pm$0.0167 & 0.4293$\pm$0.1075 \\
GR-DDPO (DDS) & 28.63$\pm$2.28 & 0.8873$\pm$0.0296 & 0.0163$\pm$0.0042 & 0.0359$\pm$0.0129 & 0.5376$\pm$0.1079 \\
GR-DDPO (DOLCE) & 30.14$\pm$1.85 & 0.9160$\pm$0.0227 & 0.0136$\pm$0.0031 & 0.0397$\pm$0.0168 & 0.4312$\pm$0.1080 \\
% GR-DDPO (DOLCE) & 30.75$\pm$1.95 & 0.9205$\pm$0.0227 & 0.0131$\pm$0.0031 & 0.0392$\pm$0.0171 & 0.4047$\pm$0.1042 \\
% LPO-FP (DDS) & 29.72$\pm$2.47 & 0.9082$\pm$0.0276 & 0.0142$\pm$0.0039 & 0.0314$\pm$0.0125 & 0.4792$\pm$0.1130 \\
% LPO-FP \& Best-of-$G$ (DDS) 
\textit{LPO-FP (DDS)} & \textbf{31.78$\pm$2.47} & \textbf{0.9238$\pm$0.0258} & \textbf{0.0122$\pm$0.0034} & \textbf{0.0277$\pm$0.0124} & \textbf{0.3678$\pm$0.0966} \\
% LPO-FP (DOLCE) & 31.02$\pm$1.99 & 0.9202$\pm$0.0228 & 0.0129$\pm$0.0031 & 0.0381$\pm$0.0167 & 0.3951$\pm$0.1080 \\
% LPO-FP \& Best-of-$G$ (DOLCE)
\textit{LPO-FP (DOLCE)} & 31.57$\pm$2.19 & 0.9237$\pm$0.0229 & 0.0125$\pm$0.0031 & 0.0375$\pm$0.0165 & 0.3715$\pm$0.1113 \\
Supervised post-training (DDS) & 29.08$\pm$2.42 & 0.8964$\pm$0.0290 & 0.0155$\pm$0.0041 & 0.0333$\pm$0.0125 & 0.5107$\pm$0.1111 \\
Supervised post-training (DOLCE) & 31.10$\pm$2.00 & 0.9182$\pm$0.0222 & 0.0130$\pm$0.0032 & 0.0389$\pm$0.0174 & 0.3904$\pm$0.1031 \\
\midrule

\multicolumn{6}{@{}l}{\textit{LIDC-IDRI}} \\
FBP & 12.28$\pm$0.88 & 0.4120$\pm$0.0635 & 0.2038$\pm$0.0265 & 0.4239$\pm$0.0235 & 0.7494$\pm$0.0235 \\
ADMM-TV & 20.49$\pm$0.60 & 0.6389$\pm$0.0393 & 0.0615$\pm$0.0054 & 0.2848$\pm$0.0356 & 0.7422$\pm$0.0295 \\
FBPConvNet & 27.19$\pm$1.83 & 0.8572$\pm$0.0425 & 0.0228$\pm$0.0065 & 0.0641$\pm$0.0286 & 0.4782$\pm$0.0621 \\
DDS & 26.05$\pm$1.46 & 0.8298$\pm$0.0337 & 0.0241$\pm$0.0050 & 0.0553$\pm$0.0190 & 0.6139$\pm$0.0867 \\
DOLCE & 27.92$\pm$1.46 & 0.8802$\pm$0.0276 & 0.0188$\pm$0.0037 & 0.0578$\pm$0.0198 & 0.4886$\pm$0.0667 \\
GR-DDPO (DDS) & 26.03$\pm$1.45 & 0.8289$\pm$0.0335 & 0.0242$\pm$0.0049 & 0.0558$\pm$0.0189 & 0.6150$\pm$0.0864 \\
GR-DDPO (DOLCE) & 27.89$\pm$1.43 & 0.8798$\pm$0.0279 & 0.0189$\pm$0.0037 & 0.0579$\pm$0.0201 & 0.4892$\pm$0.0652 \\
% GR-DDPO (DOLCE) & 28.12$\pm$1.43 & 0.8806$\pm$0.0284 & 0.0187$\pm$0.0038 & 0.0579$\pm$0.0196 & 0.4776$\pm$0.0631 \\
% LPO-FP (DDS) & 27.06$\pm$1.60 & 0.8571$\pm$0.0306 & 0.0209$\pm$0.0044 & 0.0492$\pm$0.0165 & 0.5578$\pm$0.0918 \\
% LPO-FP \& Best-of-$G$ (DDS) 
\textit{LPO-FP (DDS)} & 27.98$\pm$1.62 & 0.8678$\pm$0.0304 & 0.0193$\pm$0.0042 & \textbf{0.0464$\pm$0.0162} & 0.5051$\pm$0.0886 \\
% LPO-FP (DOLCE) & 28.28$\pm$1.39 & 0.8832$\pm$0.0278 & 0.0182$\pm$0.0037 & 0.0559$\pm$0.0197 & 0.4754$\pm$0.0683 \\
% LPO-FP \& Best-of-$G$ (DOLCE) 
\textit{LPO-FP (DOLCE)} & \textbf{28.65$\pm$1.44} & \textbf{0.8869$\pm$0.0282} & \textbf{0.0177$\pm$0.0037} & 0.0549$\pm$0.0197 & \textbf{0.4590$\pm$0.0741} \\
Supervised post-training (DDS) & 26.30$\pm$1.47 & 0.8369$\pm$0.0321 & 0.0234$\pm$0.0048 & 0.0540$\pm$0.0175 & 0.5943$\pm$0.0838 \\
Supervised post-training (DOLCE) & 28.36$\pm$1.40 & 0.8813$\pm$0.0277 & 0.0183$\pm$0.0036 & 0.0572$\pm$0.0198 & 0.4680$\pm$0.0657 \\
\midrule

\multicolumn{6}{@{}l}{\textit{NSCLC-Radiomics}} \\
FBP & 10.29$\pm$0.57 & 0.2277$\pm$0.0418 & 0.2787$\pm$0.0195 & 0.4925$\pm$0.0178 & 0.7664$\pm$0.0100 \\
ADMM-TV & 21.92$\pm$0.57 & 0.6707$\pm$0.0238 & 0.0443$\pm$0.0042 & 0.2498$\pm$0.0164 & 0.7637$\pm$0.0136 \\
FBPConvNet & 27.99$\pm$0.98 & 0.8517$\pm$0.0167 & 0.0171$\pm$0.0019 & 0.0570$\pm$0.0107 & 0.5128$\pm$0.0499 \\
DDS & 25.94$\pm$0.94 & 0.8184$\pm$0.0175 & 0.0207$\pm$0.0023 & 0.0570$\pm$0.0102 & 0.6946$\pm$0.0448 \\
DOLCE & 28.52$\pm$0.90 & 0.8672$\pm$0.0179 & 0.0154$\pm$0.0015 & 0.0486$\pm$0.0074 & 0.5031$\pm$0.0447 \\
GR-DDPO (DDS) & 25.94$\pm$0.94 & 0.8177$\pm$0.0176 & 0.0207$\pm$0.0024 & 0.0577$\pm$0.0102 & 0.6938$\pm$0.0437 \\
GR-DDPO (DOLCE) & 28.50$\pm$0.94 & 0.8664$\pm$0.0182 & 0.0155$\pm$0.0016 & 0.0487$\pm$0.0076 & 0.5055$\pm$0.0472 \\
% GR-DDPO (DOLCE) & 28.79$\pm$0.99 & 0.8637$\pm$0.0188 & 0.0154$\pm$0.0017 & 0.0493$\pm$0.0077 & 0.4866$\pm$0.0457 \\
% LPO-FP (DDS) & 26.72$\pm$1.07 & 0.8359$\pm$0.0179 & 0.0185$\pm$0.0023 & 0.0543$\pm$0.0109 & 0.6449$\pm$0.0448 \\
% LPO-FP \& Best-of-$G$ (DDS) 
\textit{LPO-FP (DDS)} & 27.55$\pm$1.13 & 0.8449$\pm$0.0175 & 0.0171$\pm$0.0022 & 0.0540$\pm$0.0108 & 0.5956$\pm$0.0506 \\
% LPO-FP (DOLCE) & 28.93$\pm$0.96 & 0.8699$\pm$0.0186 & 0.0147$\pm$0.0016 & 0.0479$\pm$0.0077 & 0.4891$\pm$0.0461 \\
% LPO-FP \& Best-of-$G$ (DOLCE)  
\textit{LPO-FP (DOLCE)} & \textbf{29.22$\pm$1.01} & \textbf{0.8725$\pm$0.0182} & \textbf{0.0144$\pm$0.0017} & \textbf{0.0473$\pm$0.0076} & \textbf{0.4753$\pm$0.0489} \\
Supervised post-training (DDS) & 26.20$\pm$0.98 & 0.8232$\pm$0.0181 & 0.0201$\pm$0.0024 & 0.0562$\pm$0.0102 & 0.6732$\pm$0.0454 \\
Supervised post-training (DOLCE) & 28.99$\pm$0.95 & 0.8671$\pm$0.0192 & 0.0148$\pm$0.0016 & 0.0488$\pm$0.0076 & 0.4841$\pm$0.0434  \\
\bottomrule
\end{tabular*}

\par\smallskip
\begin{minipage}{\textwidth}
\footnotesize
Higher PSNR and SSIM and lower MAE, LPIPS, and HFEN indicate better performance. For the patient-level bootstrap comparisons reported in the text, metrics are averaged across training seeds before patient resampling for methods evaluated with three seeds.
\end{minipage}
\end{table*}

\subsubsection{Qualitative comparison}
\begin{figure*}[!tbp]
	\centering
	\subfloat[]{\includegraphics[width=0.75\hsize]{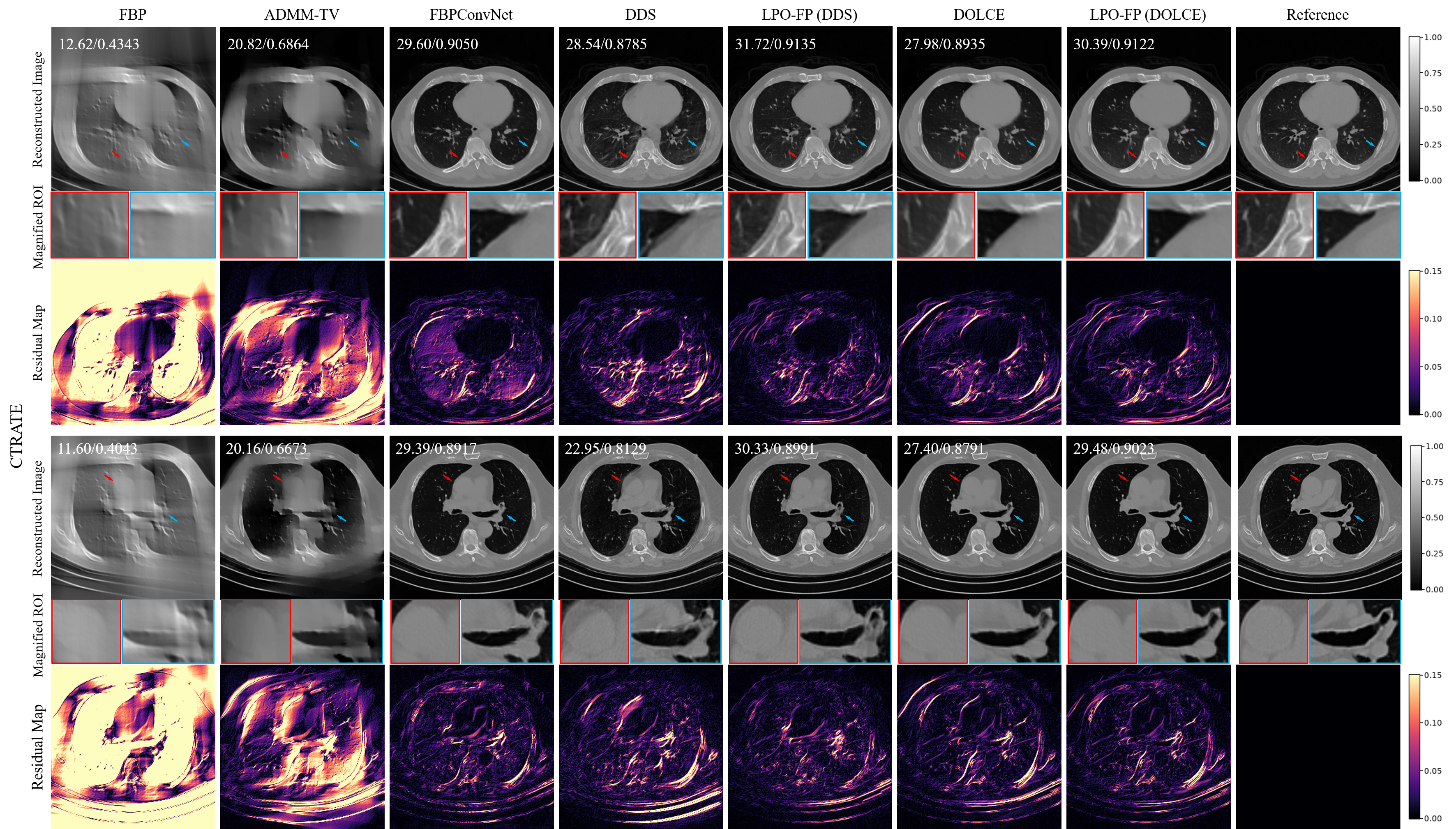}}\\
	\subfloat[]{\includegraphics[width=0.75\hsize]{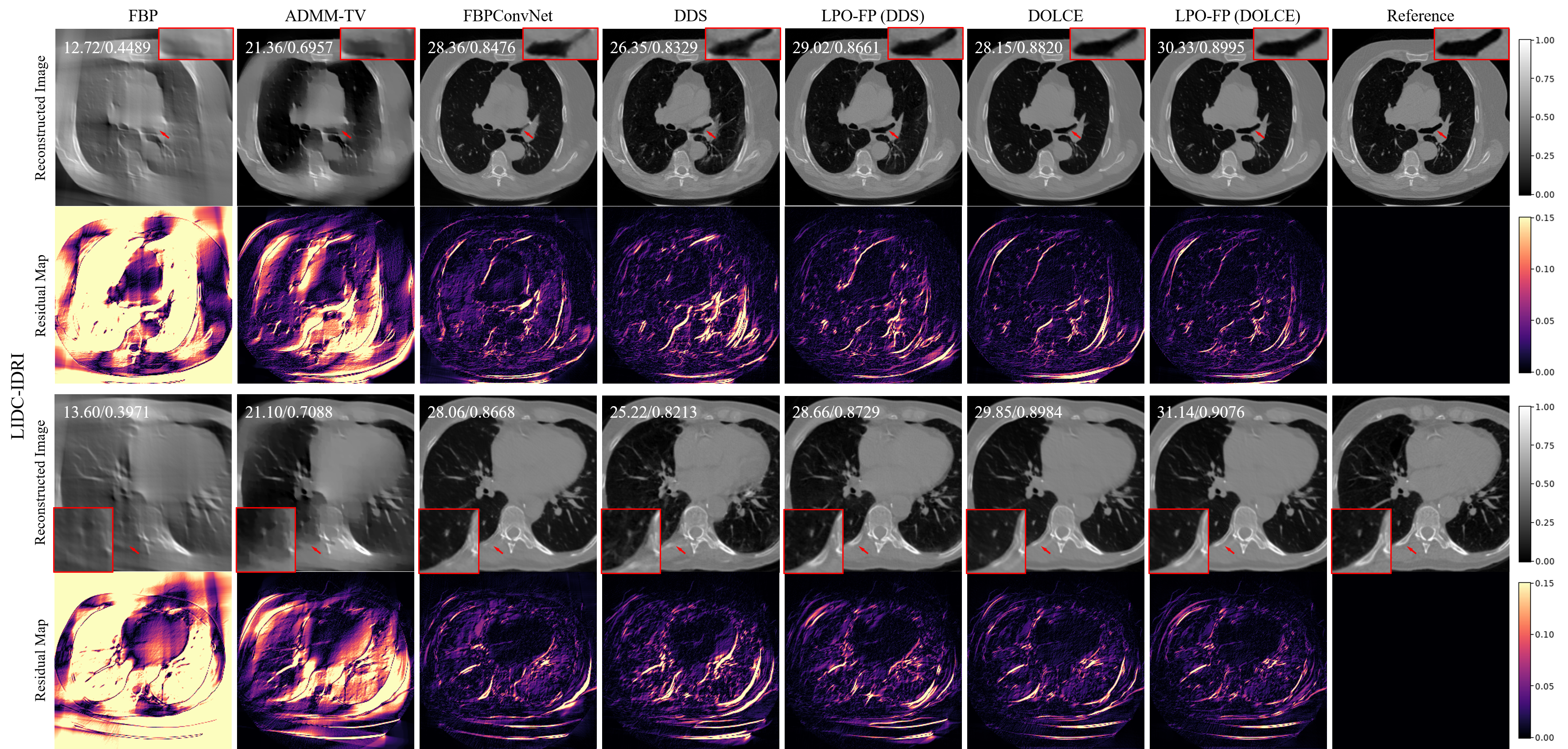}}\\
	\subfloat[]{\includegraphics[width=0.75\hsize]{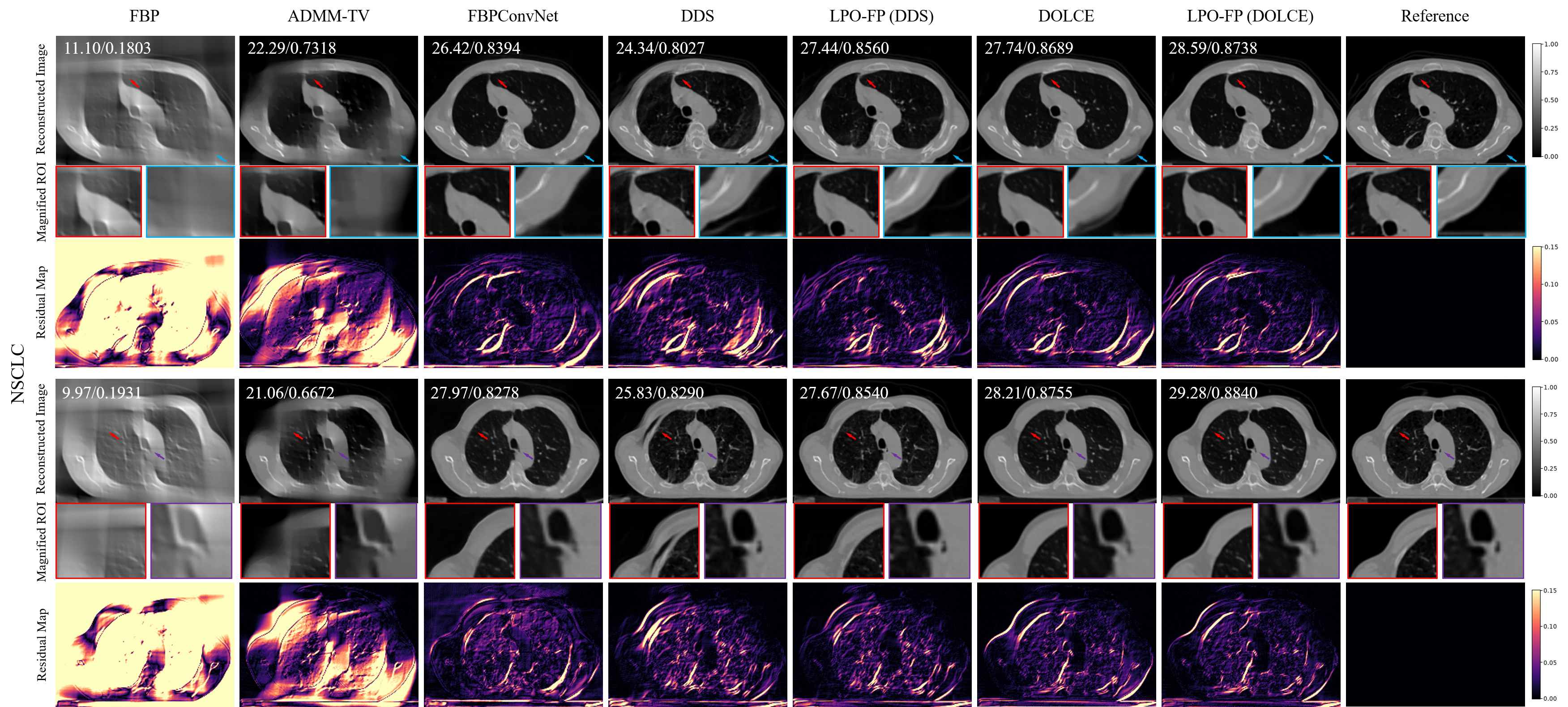}}
	\caption{Qualitative comparison of $90^\circ$ limited-angle CT reconstruction on (a) CT-RATE, (b) LIDC-IDRI, and (c) NSCLC-Radiomics. From left to right, the columns show FBP, ADMM-TV, FBPConvNet, DDS, LPO-FP (DDS), DOLCE, LPO-FP (DOLCE), and the reference image. All reconstruction and reference images are displayed using a common intensity window of $[-1000,1000]$~HU, linearly mapped to $[0,1]$ for visualization. Colored arrows mark the regions shown in the corresponding magnified views. Red and cyan insets highlight improvements with LPO-FP relative to the pretrained DDS and DOLCE backbones, respectively. Purple insets illustrate the retention of local anatomical details already consistent with the reference images in the pretrained DDS reconstructions. Residual maps show discrepancies relative to the reference images with a display window $[0,0.15]$. The numbers on each reconstruction indicate PSNR (dB)/SSIM.}
    \label{Fig2}
\end{figure*}

% Present matched cases, enlarged regions, and error maps.
% Describe artifacts, structural details, and intensity errors.
Fig.~\ref{Fig2} presents two reconstruction examples from each dataset, together with magnified regions and residual maps relative to the reference images. The corresponding PSNR and SSIM values are annotated on each reconstructed image. FBP exhibits pronounced directional streaks and blurred anatomical boundaries. ADMM-TV reduces some of these distortions but retains substantial streaking and loss of local detail. FBPConvNet produces comparatively smooth reconstructions, with fine texture less distinct in low-contrast regions than in the reference images. The pretrained DDS reconstructions achieve enhanced image textures, but exhibit local intensity inhomogeneity, while DOLCE retains localized contour discrepancies visible in the magnified views and residual maps.
Relative to the pretrained backbones, LPO-FP improves local agreement with the reference images, with reduced intensity and boundary discrepancies in the highlighted regions.

In the CT-RATE examples (Fig.~\ref{Fig2}(a)), the red insets highlight improvements with LPO-FP using DDS, including better delineation of the posterior lung--chest-wall interface in the upper example and reduced mottling in the mediastinal soft tissue in the lower example. For DOLCE, the cyan insets show closer agreement with the reference at the peripheral tissue interface in the upper example and around the airway contour in the lower example. The accompanying residual maps show reduced discrepancies in several central and peripheral regions relative to the corresponding pretrained backbones.

In the LIDC-IDRI examples (Fig.~\ref{Fig2}(b)), the red insets similarly illustrate improved local delineation with LPO-FP using DDS. The airway contour in the upper example is more clearly defined, while peripheral lung detail and the adjacent posterior chest-wall boundary in the lower example are better delineated.

On NSCLC-Radiomics (Fig.~\ref{Fig2}(c)), the red insets show reduced local irregularities and improved boundary delineation with LPO-FP using DDS. The cyan inset in the upper example shows closer agreement with the reference along the chest-wall contours for DOLCE. The purple insets in the lower example illustrate the preservation of local details already captured by the pretrained DDS model. Specifically, the airway contours and adjacent structural features that agree with the reference are largely retained after LPO-FP. Across the displayed examples, the residual maps indicate improved agreement with the reference relative to the pretrained baselines, although localized reconstruction errors remain.

\subsection{Contributions of post-training and Best-of-$G$ selection}
% Separate parameter-update effects from candidate-selection effects.
To distinguish the contributions of post-training and inference-time selection, we conduct a retrospective analysis of the archived candidate pools. Table~\ref{tab:posttraining_selection} compares four configurations for each backbone: the pretrained model, the pretrained model with Best-of-$G$ selection, LPO-FP without Best-of-$G$, and the complete LPO-FP pipeline. 
The analysis uses a post-trained model from a single training seed for each backbone--dataset combination, with matched test cases and reconstruction initializations across pretrained and post-trained models.
Single-sample results use a fixed initialization for each measurement, whereas Best-of-$G$ selects the highest-reward reconstruction from $G=8$ candidates using the same fixed total-reward scoring rule.

Without candidate selection, post-training improves all five mean metrics across the six backbone--dataset combinations.
The corresponding marginal 95\% bootstrap confidence intervals for the patient-level paired differences exclude zero in the direction of improvement.
The PSNR gains range from 0.951 to 1.401 dB for DDS and from 0.375 to 0.925 dB for DOLCE. 

Under the same Best-of-8 candidate budget, post-training retains PSNR gains of 0.859, 0.961, and 0.815 dB for DDS and 0.922, 0.383, and 0.424 dB for DOLCE on CT-RATE, LIDC-IDRI, and NSCLC-Radiomics, respectively. All six corresponding confidence intervals exclude zero, as reported in Table~\ref{tab:posttraining_psnr_ci} in the Appendix. 
Mean SSIM, MAE, and HFEN also improve in each of these matched-budget comparisons. 
For DDS on NSCLC-Radiomics, however, the complete pipeline yields a slightly higher LPIPS than the pretrained model with Best-of-8 selection (0.0540 versus 0.0530), with the confidence interval for this paired difference including zero. These results indicate that post-training provides additional performance gains even when the
candidate budget and selection rule are held fixed.

Best-of-$G$ selection improves mean PSNR for both pretrained and post-trained models, with gains of 0.269--2.440 dB and 0.232--1.898 dB, respectively. All corresponding PSNR confidence intervals exclude zero. Mean SSIM, MAE, LPIPS, and HFEN also improve when selection is enabled. However, for post-trained DDS on NSCLC-Radiomics, the LPIPS reduction from 0.0556 to 0.0540 has a confidence interval that includes zero.

\begin{table*}[!tp]
\centering
\caption{Contributions of post-training and Best-of-$G$ selection. Values are means $\pm$ standard deviations across patients. The best mean value for each metric within each backbone--dataset group is highlighted in bold. LPO-FP denotes the complete pipeline with Best-of-$G$ selection, whereas LPO-FP w/o Best-of-$G$ uses a single reconstruction. All post-trained configurations use TAP-CT-controlled reference regularization.}
\label{tab:posttraining_selection}

\small
\renewcommand{\arraystretch}{1.1}
\setlength{\tabcolsep}{4pt}
\begin{tabular*}{\textwidth}{
    @{\extracolsep{\fill}}lccccc@{}
}
\toprule
Configuration & PSNR (dB) $\uparrow$ & SSIM $\uparrow$ & MAE $\downarrow$ & LPIPS $\downarrow$ & HFEN $\downarrow$ \\
\midrule

\multicolumn{6}{@{}l}{\textit{CT-RATE}} \\
Pretrained (DDS) 
& 28.48$\pm$2.76 & 0.8863$\pm$0.0343 & 0.0164$\pm$0.0047 & 0.0357$\pm$0.0147 & 0.5520$\pm$0.1390 \\
Pretrained + Best-of-$G$ (DDS) 
& 30.92$\pm$2.43 & 0.9100$\pm$0.0279 & 0.0136$\pm$0.0039 & 0.0294$\pm$0.0113 & 0.4064$\pm$0.1003 \\
LPO-FP w/o Best-of-$G$ (DDS) 
& 29.88$\pm$2.94 & 0.9100$\pm$0.0300 & 0.0140$\pm$0.0042 & 0.0306$\pm$0.0125 & 0.4726$\pm$0.1397 \\
LPO-FP (DDS) 
& \textbf{31.78$\pm$2.47} & \textbf{0.9238$\pm$0.0258} & \textbf{0.0122$\pm$0.0034} & \textbf{0.0277$\pm$0.0124} & \textbf{0.3678$\pm$0.0966} \\
\addlinespace[2pt]

Pretrained (DOLCE)
& 30.16$\pm$1.86 & 0.9160$\pm$0.0228 & 0.0136$\pm$0.0031 & 0.0397$\pm$0.0168 & 0.4301$\pm$0.1079 \\
Pretrained + Best-of-$G$ (DOLCE)
& 30.65$\pm$1.97 & 0.9196$\pm$0.0225 & 0.0131$\pm$0.0031 & 0.0391$\pm$0.0168 & 0.4087$\pm$0.1098 \\
LPO-FP w/o Best-of-$G$ (DOLCE)
& 31.08$\pm$2.10 & 0.9210$\pm$0.0236 & 0.0128$\pm$0.0032 & 0.0380$\pm$0.0168 & 0.3933$\pm$0.1113 \\
LPO-FP (DOLCE)
& \textbf{31.57$\pm$2.19} & \textbf{0.9237$\pm$0.0229} & \textbf{0.0125$\pm$0.0031} & \textbf{0.0375$\pm$0.0165} & \textbf{0.3715$\pm$0.1113} \\
\midrule

\multicolumn{6}{@{}l}{\textit{LIDC-IDRI}} \\
Pretrained (DDS)
& 26.05$\pm$1.49 & 0.8302$\pm$0.0354 & 0.0241$\pm$0.0053 & 0.0554$\pm$0.0198 & 0.6127$\pm$0.0915 \\
Pretrained + Best-of-$G$ (DDS)
& 27.02$\pm$1.57 & 0.8436$\pm$0.0335 & 0.0222$\pm$0.0049 & 0.0509$\pm$0.0189 & 0.5571$\pm$0.0884 \\
LPO-FP w/o Best-of-$G$ (DDS)
& 27.12$\pm$1.66 & 0.8581$\pm$0.0320 & 0.0208$\pm$0.0046 & 0.0494$\pm$0.0172 & 0.5517$\pm$0.0958 \\
LPO-FP (DDS)
& \textbf{27.98$\pm$1.62} & \textbf{0.8678$\pm$0.0304} & \textbf{0.0193$\pm$0.0042} & \textbf{0.0464$\pm$0.0162} & \textbf{0.5051$\pm$0.0886} \\
\addlinespace[2pt]

Pretrained (DOLCE)
& 27.91$\pm$1.43 & 0.8798$\pm$0.0279 & 0.0188$\pm$0.0037 & 0.0578$\pm$0.0201 & 0.4881$\pm$0.0646 \\
Pretrained + Best-of-$G$ (DOLCE)
& 28.27$\pm$1.51 & 0.8836$\pm$0.0281 & 0.0183$\pm$0.0037 & 0.0568$\pm$0.0198 & 0.4734$\pm$0.0730 \\
LPO-FP w/o Best-of-$G$ (DOLCE)
& 28.29$\pm$1.35 & 0.8834$\pm$0.0280 & 0.0182$\pm$0.0037 & 0.0558$\pm$0.0198 & 0.4748$\pm$0.0655 \\
LPO-FP (DOLCE)
& \textbf{28.65$\pm$1.44} & \textbf{0.8869$\pm$0.0282} & \textbf{0.0177$\pm$0.0037} & \textbf{0.0549$\pm$0.0197} & \textbf{0.4590$\pm$0.0741} \\
\midrule

\multicolumn{6}{@{}l}{\textit{NSCLC-Radiomics}} \\
Pretrained (DDS)
& 25.90$\pm$1.16 & 0.8161$\pm$0.0209 & 0.0208$\pm$0.0028 & 0.0579$\pm$0.0115 & 0.6980$\pm$0.0694 \\
Pretrained + Best-of-$G$ (DDS)
& 26.74$\pm$1.15 & 0.8288$\pm$0.0186 & 0.0191$\pm$0.0023 & \textbf{0.0530$\pm$0.0093} & 0.6479$\pm$0.0582 \\
LPO-FP w/o Best-of-$G$ (DDS)
& 26.85$\pm$1.19 & 0.8346$\pm$0.0210 & 0.0184$\pm$0.0025 & 0.0556$\pm$0.0121 & 0.6328$\pm$0.0603 \\
LPO-FP (DDS)
& \textbf{27.55$\pm$1.13} & \textbf{0.8449$\pm$0.0175} & \textbf{0.0171$\pm$0.0022} & 0.0540$\pm$0.0108 & \textbf{0.5956$\pm$0.0506} \\
\addlinespace[2pt]

Pretrained (DOLCE)
& 28.52$\pm$0.94 & 0.8665$\pm$0.0182 & 0.0154$\pm$0.0016 & 0.0487$\pm$0.0076 & 0.5042$\pm$0.0471 \\
Pretrained + Best-of-$G$ (DOLCE)
& 28.79$\pm$0.94 & 0.8690$\pm$0.0180 & 0.0151$\pm$0.0016 & 0.0478$\pm$0.0075 & 0.4921$\pm$0.0470 \\
LPO-FP w/o Best-of-$G$ (DOLCE)
& 28.98$\pm$0.97 & 0.8702$\pm$0.0184 & 0.0147$\pm$0.0016 & 0.0477$\pm$0.0076 & 0.4874$\pm$0.0493 \\
LPO-FP (DOLCE)
& \textbf{29.22$\pm$1.01} & \textbf{0.8725$\pm$0.0182} & \textbf{0.0144$\pm$0.0017} & \textbf{0.0473$\pm$0.0076} & \textbf{0.4753$\pm$0.0489} \\
\bottomrule
\end{tabular*}

\par\smallskip
\begin{minipage}{\textwidth}
\footnotesize
\raggedright
Best-of-$G$ uses $G=8$ candidates and the same fixed total-reward scoring rule for pretrained and post-trained models.
Metrics are first averaged over slices within each patient. The reported means and standard deviations are then computed across equally weighted patients.
\end{minipage}
\end{table*}

\begin{figure}[!tbp]
	\centering
	{\includegraphics[width=0.9\hsize]{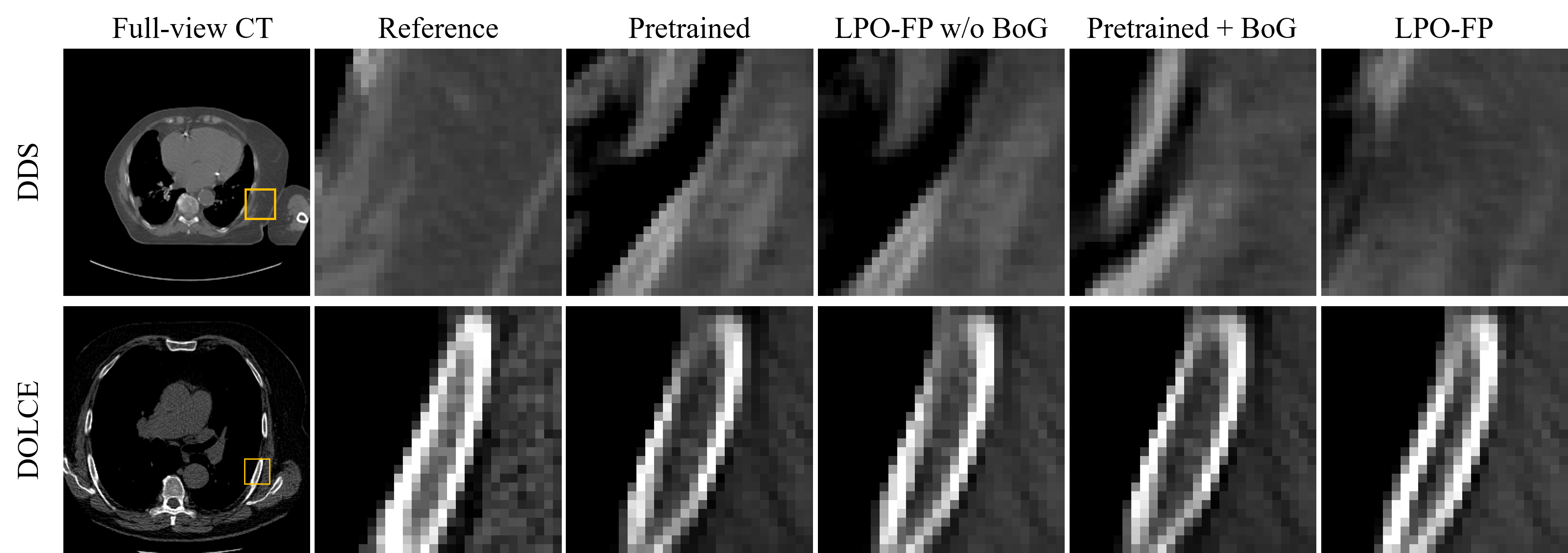}}
	\caption{Qualitative comparison of post-training and Best-of-$G$ candidate selection for DDS (top row) and DOLCE (bottom row). The leftmost column shows the full-view CT reference images, with yellow boxes marking the magnified regions. The remaining columns show, from left to right, the reference, pretrained reconstruction, LPO-FP without Best-of-$G$, pretrained reconstruction with Best-of-$G$, and the complete LPO-FP pipeline. All images within each row, including the full-view reference and magnified views, are displayed using a common intensity window of $[-300,500]$~HU for DDS and $[-100,450]$~HU for DOLCE. Both configurations with candidate selection use $G=8$ and the same fixed total-reward scoring rule.}
    \label{Fig4}
\end{figure}

Fig.~\ref{Fig4} illustrates the visual effects of post-training and candidate selection. For DDS, both single-sample reconstructions retain a pronounced low-intensity band that differs from the reference. Best-of-$G$ selection with the pretrained model changes the spatial pattern of these distortions, but substantial discrepancies remain. Under the same candidate budget, the complete LPO-FP pipeline shows closer agreement with the reference intensity distribution and local boundaries. For DOLCE, the differences are more subtle and concentrated around the highlighted osseous structure, whose contour and apparent thickness more closely resemble the reference with the complete pipeline.

\subsection{Effect of TAP-CT-controlled reference regularization}
\label{sec:results_regularization}
\begin{figure}[!tbp]
	\centering
	{\includegraphics[width=0.9\hsize]{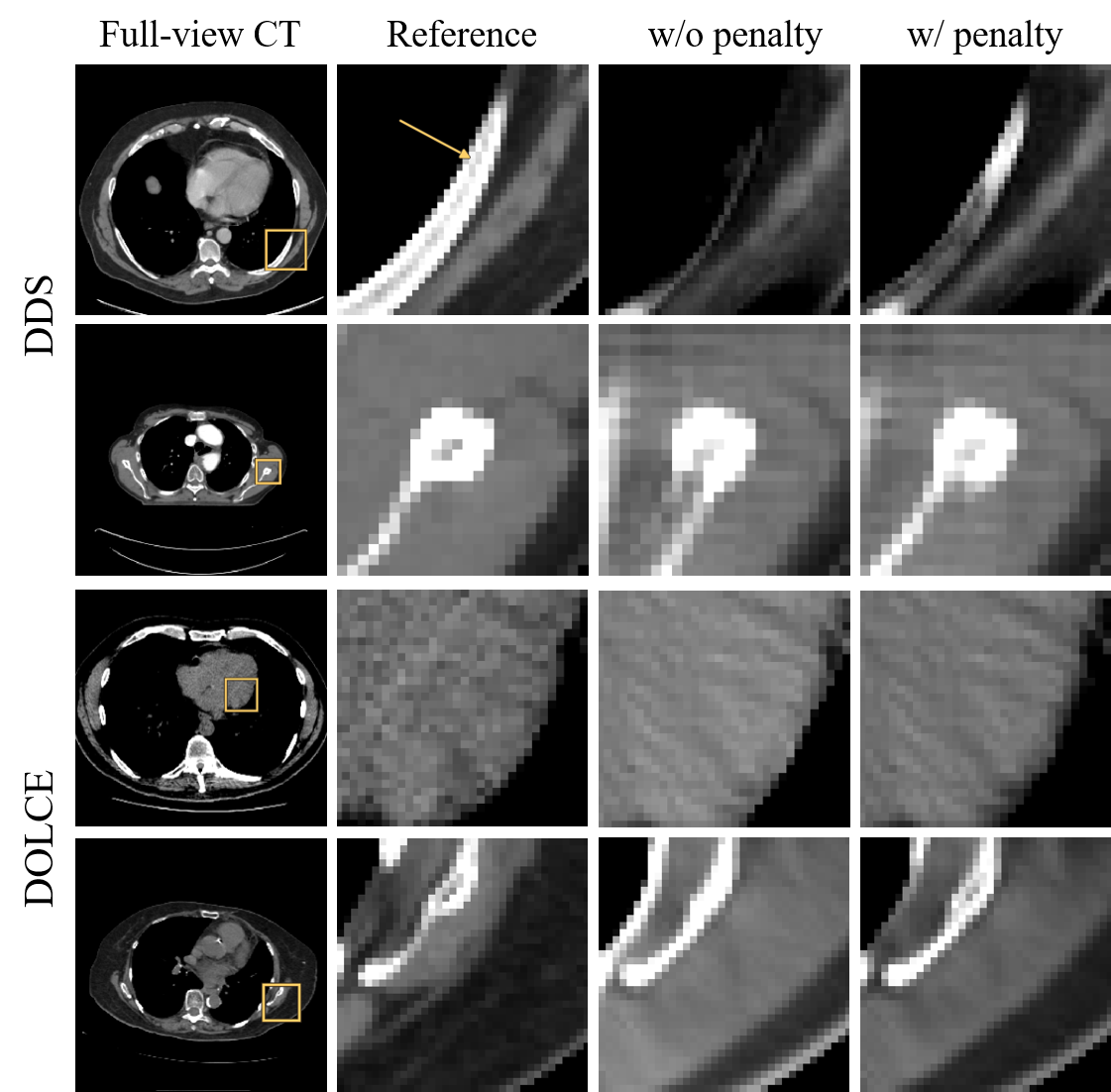}}
	\caption{Visual comparison of FP-listwise reconstructions with and without TAP-CT-controlled reference regularization. The leftmost column shows the reference images, with yellow boxes indicating the regions displayed in the magnified views. The three magnified columns show the reference, reconstruction without reference regularization, and reconstruction with TAP-CT-controlled reference regularization from left to right. From top to bottom, the display windows are $[-160, 240]$, $[-150, 300]$, $[-60, 180]$, and $[-150, 300]$~HU, respectively. All reconstructions are obtained without Best-of-$G$ selection.}
    \label{Fig3}
\end{figure}

Fig.~\ref{Fig3} provides a visual comparison of reconstructions with and without TAP-CT-controlled reference regularization. For DDS, the unregularized reconstructions exhibit reduced contrast or contour discrepancies in the highlighted osseous structures. TAP-CT control yields clearer delineation of the high-intensity chest-wall boundaries and closer agreement with the reference contours.
For DOLCE, the cardiac soft-tissue region in the third row exhibits elevated intensities and an overly smooth appearance relative to the reference when reference regularization is omitted. TAP-CT control reduces this local intensity discrepancy, with the ROI MAE decreasing from 37.5 to 18.7~HU.
In the bottom row, TAP-CT control improves the delineation of the high-attenuation osseous structure on the left side of the ROI, with its contour and spatial extent more closely matching the reference image.

Table~\ref{tab:regularization_ablation} compares FP-listwise post-training without explicit reference regularization, with fixed-coefficient reference regularization, and with TAP-CT-controlled reference regularization. All configurations are evaluated without Best-of-$G$ selection to assess the effect of regularization separately from inference-time candidate selection.

For DDS, TAP-CT-controlled regularization improves all five mean metrics relative to post-training without reference regularization across the three datasets. The mean PSNR gains are approximately 0.20, 0.11, and 0.15 dB on CT-RATE, LIDC-IDRI, and NSCLC-Radiomics, respectively, accompanied by higher SSIM and lower MAE, LPIPS, and HFEN. Fixed-coefficient regularization also reduces LPIPS on all three datasets, but yields lower PSNR and higher HFEN than the unregularized configuration. Compared with the fixed coefficient, TAP-CT control increases mean PSNR by approximately 0.39, 0.21, and 0.29 dB, respectively, and improves SSIM, MAE, and HFEN on every dataset. The fixed coefficient nevertheless achieves lower LPIPS on LIDC-IDRI and NSCLC-Radiomics (0.0481 versus 0.0494 and 0.0528 versus 0.0557, respectively), indicating a trade-off between the reported quality measures.

For DOLCE, TAP-CT-controlled regularization increases mean PSNR by approximately 0.33, 0.17, and 0.21 dB relative to the unregularized configuration on CT-RATE, LIDC-IDRI, and NSCLC-Radiomics, respectively. SSIM also increases, while MAE and HFEN decrease on all three datasets. LPIPS decreases on CT-RATE and NSCLC-Radiomics, whereas the unregularized configuration retains a slightly lower LPIPS on LIDC-IDRI (0.0555 versus 0.0558). Relative to fixed-coefficient regularization, TAP-CT control yields higher mean PSNR and SSIM and lower MAE and HFEN for DOLCE on LIDC-IDRI and NSCLC-Radiomics. On CT-RATE, the two regularized configurations have the same reported PSNR of 31.08 dB. The fixed coefficient yields higher SSIM and lower HFEN, while TAP-CT control yields lower MAE. Their LPIPS values are identical at the displayed precision on all three datasets.

Across both backbones, TAP-CT control yields higher mean PSNR and SSIM and lower MAE and HFEN than fixed-coefficient regularization in five of the six backbone--dataset combinations.

\begin{table*}[!t]
\centering
\caption{Ablation of reference regularization for FP-listwise post-training across three datasets. Values are reported as means $\pm$ standard deviations across patients.
The best mean value for each metric within each backbone--dataset group is highlighted in bold, including ties at the displayed precision. All configurations are evaluated without Best-of-$G$ selection.}
\label{tab:regularization_ablation}
\small
\renewcommand{\arraystretch}{1.1}
\setlength{\tabcolsep}{4pt}

\begin{tabular*}{\textwidth}{
    @{\extracolsep{\fill}}llccccc@{}}
\toprule
Backbone & Reference regularization
& PSNR (dB) $\uparrow$ & SSIM $\uparrow$ & MAE $\downarrow$ & LPIPS $\downarrow$ & HFEN $\downarrow$ \\
\midrule

\multicolumn{7}{@{}l}{\textit{CT-RATE}} \\
DDS & None
& 29.68$\pm$2.38
& 0.9065$\pm$0.0273
& 0.0145$\pm$0.0038
& 0.0349$\pm$0.0136
& 0.4746$\pm$0.1082 \\
& Fixed coefficient
& 29.49$\pm$2.42
& 0.9053$\pm$0.0276
& 0.0144$\pm$0.0039
& 0.0308$\pm$0.0122
& 0.4941$\pm$0.1107 \\
& TAP-CT-controlled
& \textbf{29.88$\pm$2.94}
& \textbf{0.9100$\pm$0.0300}
& \textbf{0.0140$\pm$0.0042}
& \textbf{0.0306$\pm$0.0125}
& \textbf{0.4726$\pm$0.1397} \\
\addlinespace[2pt]

DOLCE & None
& 30.75$\pm$2.06
& 0.9176$\pm$0.0230
& 0.0132$\pm$0.0032
& 0.0382$\pm$0.0166
& 0.4074$\pm$0.1117 \\
& Fixed coefficient
& \textbf{31.08$\pm$2.08}
& \textbf{0.9218$\pm$0.0238}
& 0.0129$\pm$0.0032
& \textbf{0.0380$\pm$0.0167}
& \textbf{0.3917$\pm$0.1089} \\
& TAP-CT-controlled
& \textbf{31.08$\pm$2.10}
& 0.9210$\pm$0.0236
& \textbf{0.0128$\pm$0.0032}
& \textbf{0.0380$\pm$0.0168}
& 0.3933$\pm$0.1113 \\
\midrule

\multicolumn{7}{@{}l}{\textit{LIDC-IDRI}} \\
DDS & None
& 27.01$\pm$1.53
& 0.8557$\pm$0.0296
& 0.0213$\pm$0.0043
& 0.0536$\pm$0.0167
& 0.5521$\pm$0.0847 \\
& Fixed coefficient
& 26.91$\pm$1.62
& 0.8540$\pm$0.0313
& 0.0212$\pm$0.0045
& \textbf{0.0481$\pm$0.0168}
& 0.5709$\pm$0.0954 \\
& TAP-CT-controlled
& \textbf{27.12$\pm$1.66}
& \textbf{0.8581$\pm$0.0320}
& \textbf{0.0208$\pm$0.0046}
& 0.0494$\pm$0.0172
& \textbf{0.5517$\pm$0.0958} \\
\addlinespace[2pt]

DOLCE & None
& 28.12$\pm$1.36
& 0.8813$\pm$0.0274
& 0.0184$\pm$0.0036
& \textbf{0.0555$\pm$0.0196}
& 0.4840$\pm$0.0662 \\
& Fixed coefficient
& 28.19$\pm$1.29
& 0.8827$\pm$0.0286
& 0.0184$\pm$0.0037
& 0.0558$\pm$0.0199
& 0.4794$\pm$0.0673 \\
& TAP-CT-controlled
& \textbf{28.29$\pm$1.35}
& \textbf{0.8834$\pm$0.0280}
& \textbf{0.0182$\pm$0.0037}
& 0.0558$\pm$0.0198
& \textbf{0.4748$\pm$0.0655} \\
\midrule

\multicolumn{7}{@{}l}{\textit{NSCLC-Radiomics}} \\
DDS & None
& 26.70$\pm$1.04
& 0.8327$\pm$0.0178
& 0.0189$\pm$0.0023
& 0.0603$\pm$0.0112
& 0.6365$\pm$0.0403 \\
& Fixed coefficient
& 26.56$\pm$1.08
& 0.8343$\pm$0.0179
& 0.0187$\pm$0.0022
& \textbf{0.0528$\pm$0.0106}
& 0.6591$\pm$0.0464 \\
& TAP-CT-controlled
& \textbf{26.85$\pm$1.19}
& \textbf{0.8346$\pm$0.0210}
& \textbf{0.0184$\pm$0.0025}
& 0.0557$\pm$0.0122
& \textbf{0.6328$\pm$0.0603} \\
\addlinespace[2pt]

DOLCE & None
& 28.77$\pm$0.94
& 0.8683$\pm$0.0184
& 0.0149$\pm$0.0016
& 0.0478$\pm$0.0076
& 0.4997$\pm$0.0497 \\
& Fixed coefficient
& 28.94$\pm$0.95
& 0.8693$\pm$0.0181
& 0.0148$\pm$0.0017
& \textbf{0.0477$\pm$0.0077}
& 0.4902$\pm$0.0505 \\
& TAP-CT-controlled
& \textbf{28.98$\pm$0.97}
& \textbf{0.8702$\pm$0.0184}
& \textbf{0.0147$\pm$0.0016}
& \textbf{0.0477$\pm$0.0076}
& \textbf{0.4874$\pm$0.0493} \\
\bottomrule
\end{tabular*}
\par\smallskip
\end{table*}

\subsection{Ablation of reward components}
\label{sec:results_reward}
Table~\ref{tab:reward_ablation} compares the full training reward with component-removal configurations and within-group reward shuffling. All configurations are evaluated without Best-of-$G$ selection. Shuffling preserves the reward values within each candidate group but disrupts their correspondence with the reconstructions. Compared with shuffled rewards, the full reward achieves better mean values across all five metrics in all six backbone--dataset combinations. The corresponding PSNR gains are approximately 1.32, 1.02, and 0.92 dB for DDS and 0.74, 0.30, and 0.40 dB for DOLCE on CT-RATE, LIDC-IDRI, and NSCLC-Radiomics, respectively.

Removing individual reward components produces smaller, metric-dependent changes. For DOLCE, removing the measurement terms reduces mean PSNR, SSIM, and HFEN performance on all three datasets, whereas the effects are less consistent for DDS. Removing frequency consensus slightly improves SSIM and LPIPS for DDS, but yields lower PSNR and higher HFEN. Removing the diffusion prior also lowers DDS LPIPS while reducing PSNR and increasing HFEN. For DOLCE, removing auxiliary components even yields slight improvements in selected metrics.

\begin{figure}[!tbp]
	\centering
	{\includegraphics[width=0.9\hsize]{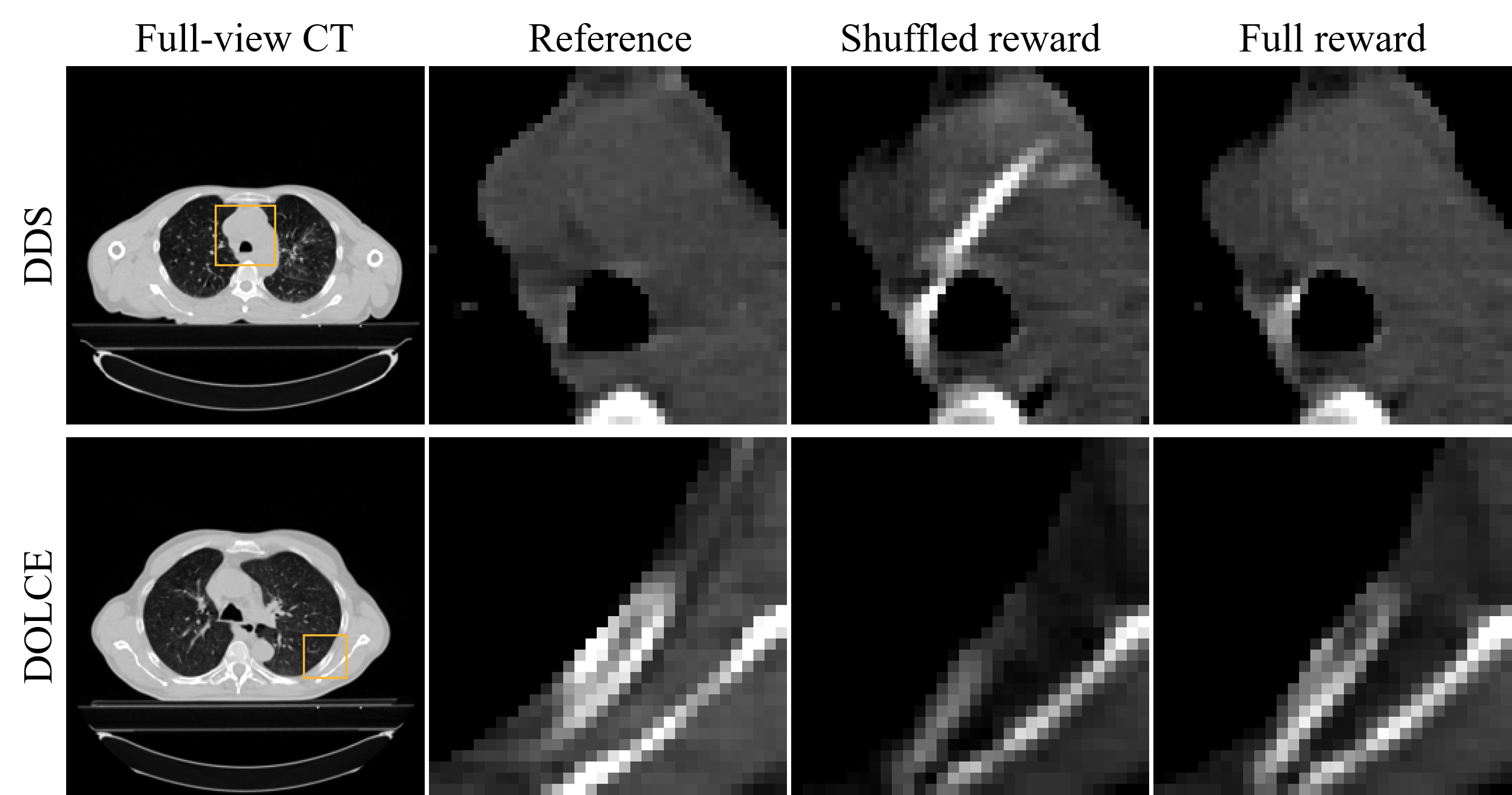}}
	\caption{Qualitative comparison of full and shuffled training rewards for DDS and DOLCE on NSCLC-Radiomics. From left to right, the columns show the full-slice reference image, the reference ROI, and reconstructions obtained with shuffled rewards and the full reward. Yellow boxes indicate the magnified regions. Full-slice images and magnified ROIs are displayed using intensity windows of $[-1000,400]$~HU and $[-100,400]$~HU, respectively. All reconstructions are obtained without Best-of-$G$ selection using matched reconstruction initializations.}
    \label{Fig5}
\end{figure}

Fig.~\ref{Fig5} illustrates the effects of reward shuffling in two NSCLC-Radiomics examples. For DDS, the reconstruction obtained with shuffled rewards exhibits a pronounced high-intensity band in the mediastinal soft tissue that is absent from the reference. The full reward substantially reduces this discrepancy, with ROI MAE decreasing from 57.1 to 33.8~HU. For DOLCE, shuffled rewards yield insufficient recovery of the high-intensity osseous structure in the highlighted chest-wall region. The full reward more closely reproduces its intensity and contour, reducing ROI MAE from 108.0 to 76.7~HU.

Overall, the component-removal results show trade-offs among the evaluation metrics, whereas reward shuffling consistently degrades reconstruction quality relative to the full reward.
These findings support the importance of preserving meaningful correspondence between candidates and their reward values.

\begin{table*}[!t]
\centering
\caption{Ablation of training reward components across three datasets. All configurations are evaluated without Best-of-$G$ selection. Values are means $\pm$ standard deviations across patients. The best and worst mean values for each metric within each backbone--dataset group is highlighted in bold and italics, respectively.}
\label{tab:reward_ablation}
\small
\renewcommand{\arraystretch}{1.1}
\setlength{\tabcolsep}{3.5pt}
\begin{tabular*}{\textwidth}{@{\extracolsep{\fill}}llccccc@{}}
\toprule
Backbone & Training reward & PSNR (dB) $\uparrow$ & SSIM $\uparrow$ & MAE $\downarrow$ & LPIPS $\downarrow$ & HFEN $\downarrow$ \\
\midrule

\multicolumn{7}{@{}l}{\textit{CT-RATE}} \\
DDS & Full reward
& \textbf{29.88$\pm$2.94}
& 0.9100$\pm$0.0300
& \textbf{0.0140$\pm$0.0042}
& 0.0306$\pm$0.0125
& 0.4726$\pm$0.1397 \\
& w/o measurement terms
& \textbf{29.88$\pm$2.85}
& 0.9093$\pm$0.0305
& 0.0141$\pm$0.0042
& 0.0314$\pm$0.0127
& \textbf{0.4697$\pm$0.1378} \\
& w/o frequency consensus
& 29.85$\pm$2.90
& \textbf{0.9102$\pm$0.0296}
& 0.0141$\pm$0.0042
& \textbf{0.0304$\pm$0.0124}
& 0.4739$\pm$0.1392 \\
& w/o diffusion prior
& 29.79$\pm$2.94
& 0.9099$\pm$0.0296
& 0.0141$\pm$0.0042
& \textbf{0.0304$\pm$0.0124}
& 0.4777$\pm$0.1389 \\
& Shuffled rewards
& \textit{28.57$\pm$2.80}
& \textit{0.8878$\pm$0.0344}
& \textit{0.0163$\pm$0.0047}
& \textit{0.0351$\pm$0.0145}
& \textit{0.5476$\pm$0.1399} \\
\addlinespace[2pt]

DOLCE & Full reward
& 31.08$\pm$2.10
& 0.9210$\pm$0.0236
& \textbf{0.0128$\pm$0.0032}
& 0.0380$\pm$0.0168
& 0.3933$\pm$0.1113 \\
& w/o measurement terms
& 30.81$\pm$2.12
& 0.9179$\pm$0.0242
& 0.0131$\pm$0.0032
& 0.0383$\pm$0.0169
& 0.4068$\pm$0.1140 \\
& w/o frequency consensus
& 31.10$\pm$2.11
& 0.9211$\pm$0.0236
& 0.0129$\pm$0.0032
& \textbf{0.0379$\pm$0.0168}
& 0.3927$\pm$0.1114 \\
& w/o diffusion prior
& \textbf{31.11$\pm$2.09}
& \textbf{0.9217$\pm$0.0234}
& 0.0129$\pm$0.0031
& 0.0380$\pm$0.0168
& \textbf{0.3915$\pm$0.1103} \\
& Shuffled rewards
& \textit{30.34$\pm$1.84} & \textit{0.9177$\pm$0.0222} & \textit{0.0134$\pm$0.0030} & \textit{0.0396$\pm$0.0169} & \textit{0.4171$\pm$0.1052} \\
\midrule

\multicolumn{7}{@{}l}{\textit{LIDC-IDRI}} \\
DDS & Full reward
& \textbf{27.12$\pm$1.66}
& 0.8581$\pm$0.0320
& \textbf{0.0208$\pm$0.0046}
& 0.0494$\pm$0.0172
& 0.5517$\pm$0.0958 \\
& w/o measurement terms
& 27.11$\pm$1.66
& 0.8578$\pm$0.0318
& 0.0209$\pm$0.0046
& 0.0504$\pm$0.0173
& \textbf{0.5490$\pm$0.0949} \\
& w/o frequency consensus
& 27.11$\pm$1.68
& \textbf{0.8584$\pm$0.0319}
& 0.0209$\pm$0.0046
& \textbf{0.0490$\pm$0.0173}
& 0.5526$\pm$0.0971 \\
& w/o diffusion prior
& 27.07$\pm$1.65
& 0.8577$\pm$0.0320
& 0.0209$\pm$0.0047
& 0.0493$\pm$0.0171
& 0.5542$\pm$0.0945 \\
& Shuffled rewards
& \textit{26.10$\pm$1.50}
& \textit{0.8318$\pm$0.0352}
& \textit{0.0239$\pm$0.0052}
& \textit{0.0548$\pm$0.0197}
& \textit{0.6102$\pm$0.0911} \\
\addlinespace[2pt]

DOLCE & Full reward
& \textbf{28.29$\pm$1.35}
& 0.8834$\pm$0.0280
& \textbf{0.0182$\pm$0.0037}
& 0.0558$\pm$0.0198
& 0.4748$\pm$0.0655 \\
& w/o measurement terms
& 28.24$\pm$1.36
& 0.8820$\pm$0.0278
& 0.0183$\pm$0.0037
& \textbf{0.0557$\pm$0.0198}
& 0.4766$\pm$0.0633 \\
& w/o frequency consensus
& \textbf{28.29$\pm$1.34}
& 0.8834$\pm$0.0280
& \textbf{0.0182$\pm$0.0037}
& \textbf{0.0557$\pm$0.0198}
& 0.4748$\pm$0.0652 \\
& w/o diffusion prior
& 28.28$\pm$1.36
& \textbf{0.8836$\pm$0.0281}
& \textbf{0.0182$\pm$0.0037}
& 0.0559$\pm$0.0198
& \textbf{0.4744$\pm$0.0657} \\
& Shuffled rewards
& \textit{27.99$\pm$1.44} & \textit{0.8807$\pm$0.0278} & \textit{0.0188$\pm$0.0037} & \textit{0.0581$\pm$0.0201} & \textit{0.4809$\pm$0.0637} \\
\midrule

\multicolumn{7}{@{}l}{\textit{NSCLC-Radiomics}} \\
DDS & Full reward
& \textbf{26.85$\pm$1.19}
& 0.8346$\pm$0.0210
& \textbf{0.0184$\pm$0.0025}
& 0.0557$\pm$0.0122
& \textbf{0.6328$\pm$0.0603} \\
& w/o measurement terms
& 26.79$\pm$1.17
& 0.8335$\pm$0.0205
& 0.0186$\pm$0.0025
& 0.0573$\pm$0.0118
& 0.6350$\pm$0.0569 \\
& w/o frequency consensus
& 26.80$\pm$1.21
& \textbf{0.8347$\pm$0.0211}
& \textbf{0.0184$\pm$0.0025}
& \textbf{0.0551$\pm$0.0122}
& 0.6375$\pm$0.0628 \\
& w/o diffusion prior
& 26.78$\pm$1.21
& 0.8337$\pm$0.0215
& 0.0185$\pm$0.0026
& 0.0553$\pm$0.0124
& 0.6368$\pm$0.0631 \\
& Shuffled rewards
& \textit{25.93$\pm$1.16}
& \textit{0.8170$\pm$0.0210}
& \textit{0.0207$\pm$0.0028}
& \textit{0.0573$\pm$0.0115}
& \textit{0.6963$\pm$0.0698} \\
\addlinespace[2pt]

DOLCE & Full reward
& 28.98$\pm$0.97
& 0.8702$\pm$0.0184
& \textbf{0.0147$\pm$0.0016}
& \textbf{0.0477$\pm$0.0076}
& 0.4874$\pm$0.0493 \\
& w/o measurement terms
& 28.89$\pm$0.95
& 0.8679$\pm$0.0184
& 0.0148$\pm$0.0016
& 0.0481$\pm$0.0076
& 0.4922$\pm$0.0499 \\
& w/o frequency consensus
& \textbf{29.00$\pm$0.97}
& 0.8703$\pm$0.0184
& \textbf{0.0147$\pm$0.0016}
& \textbf{0.0477$\pm$0.0075}
& \textbf{0.4869$\pm$0.0495} \\
& w/o diffusion prior
& 28.97$\pm$0.97
& \textbf{0.8704$\pm$0.0186}
& \textbf{0.0147$\pm$0.0016}
& \textbf{0.0477$\pm$0.0076}
& 0.4871$\pm$0.0486 \\
& Shuffled rewards
& \textit{28.58$\pm$0.97} & \textit{0.8661$\pm$0.0187} & \textit{0.0154$\pm$0.0016} & \textit{0.0490$\pm$0.0077} & \textit{0.4996$\pm$0.0461} \\
\bottomrule
\end{tabular*}
\par\smallskip
\begin{minipage}{\textwidth}
\footnotesize
The measurement ablation removes the DC reward term, the prior ablation removes diffusion-prior terms, and the consensus ablation removes the frequency-consensus term. Shuffled rewards permute the full reward values among candidates within each group.
\end{minipage}
\end{table*}

\section{Discussion}
\label{sec:discussion}
This study demonstrates that reconstruction-derived preferences can support dataset-specific post-training of diffusion models for limited-angle CT without paired reconstruction targets. Measurement fidelity, candidate consensus, and frozen diffusion-prior consistency provide feedback for adapting pretrained predictors. The resulting models are subsequently applied to unseen patients from the corresponding dataset, with their parameters held fixed during inference. 
Improvements with both unconditional DDS and measurement-conditioned DOLCE across three datasets under the evaluated $90^\circ$ acquisition setting support the applicability of this framework to these two backbone types.

GR-DDPO and LPO-FP differ in how reconstruction rewards guide parameter updates. GR-DDPO uses group-standardized rewards in policy-gradient optimization, whereas LPO-FP matches a reward-derived target distribution using reference-relative denoising scores on forward-perturbed candidates.
Table~\ref{tab:main_results} shows that the complete LPO-FP pipeline achieves better mean values across all five metrics than the evaluated GR-DDPO configuration for both backbones on all three datasets. Furthermore, the configurations without explicit reference regularization or Best-of-$G$ selection in Table~\ref{tab:regularization_ablation} achieve higher mean PSNR and SSIM and lower MAE and HFEN than GR-DDPO across all six backbone--dataset combinations. LPIPS is also lower in five combinations, with DDS on NSCLC-Radiomics being the exception. These comparisons indicate that favorable results are also obtained with FP-listwise post-training alone, although they do not isolate the update objective as the sole source of the performance differences. 
Further tuning of the training schedule and adapter deployment may improve GR-DDPO performance.

Post-training and Best-of-$G$ selection contribute at different stages of reconstruction. Post-training modifies the diffusion predictor and thereby changes the distribution of generated candidates, whereas Best-of-$G$ selects among candidates from a fixed model using the reconstruction reward. The gains obtained by applying selection to pretrained backbones show that existing reconstruction variability can be exploited without parameter updates. Conversely, the gains retained under a matched candidate budget and selection rule support an additional contribution from learned adaptation.

The magnitude of these gains also differs between backbones. Under single-sample inference, DDS shows larger mean PSNR gains from post-training than DOLCE on all three datasets. DDS also benefits more from Best-of-$G$ selection, both before and after post-training. One possible explanation is that direct measurement conditioning in DOLCE constrains variability associated with the reconstruction initialization, while its stronger pretrained performance may leave less room for improvement. Greater variation in candidate quality could provide more opportunities for selection, provided that the reward identifies the better reconstructions. This interpretation remains tentative because the effects of conditioning and candidate variability are not isolated in the present experiments. 
Nevertheless, these observations support the complementary roles of post-training and inference-time candidate selection in improving reconstruction quality.

In the present framework, TAP-CT guides adaptive reference regularization rather than contributing directly to the candidate reward. Similarity to an unpaired CT reference bank provides information about representation agreement, but does not establish anatomical correctness for a particular measurement. Directly maximizing this similarity could favor features prevalent in the reference bank without corresponding improvements in reconstruction fidelity. Instead, paired TAP-CT score changes between current and pretrained reconstructions on fixed probes adjust the strength of an explicit noise-prediction penalty toward the pretrained predictor. This separates representation monitoring from the feedback used to construct candidate preferences. The regularization ablation supports the utility of this approach, with improvements over a fixed coefficient in most backbone--dataset combinations and trade-offs in individual metrics. 
However, these experiments do not establish that representation-guided regularization is preferable to incorporating TAP-CT into the reward.
Future work could examine how representation changes relate to reconstruction errors under domain shift and compare alternative uses of foundation-model features for preference construction and adaptation control.

The reward ablation highlights the importance of informative feedback for constructing candidate preferences. Within-group shuffling preserves the reward values in each group but disrupts their assignment to the corresponding reconstructions.
Its consistently poorer mean performance relative to the full reward supports the usefulness of candidate--reward correspondence for adaptation. In LPO-FP, rewards define a soft preference distribution over completed reconstructions without providing paired image targets. 
Both candidate ordering and relative reward differences influence this distribution, so a component's contribution depends on how it changes the preferences within the available candidate pool.

The smaller, metric-dependent effects of component removal may reflect overlapping information among reward components and constraints already imposed by the reconstruction procedure. 
Removing the measurement reward leaves the data-consistency updates intact, while removing the diffusion-prior reward does not remove the learned diffusion prior from candidate generation.
These ablations therefore assess the additional feedback supplied by each reward component within the existing reconstruction framework. The results support the composite reward as a useful source of preference feedback, without indicating that every component improves every metric.
Future work could explore alternative reward formulations and assess whether they provide complementary information for candidate preference construction and improve reconstruction quality.

From a practical perspective, LPO-FP offers a route to adapting existing reconstruction models when acquiring matched full-view reference images for post-training is impractical. Its application requires measurements representative of the intended deployment setting, suitable pretrained predictors, and unpaired CT reference data. The framework remains dependent on pretrained diffusion priors for candidate generation and reward evaluation, which may limit adaptation when the target data differ substantially from the pretraining distribution. The present evaluation focuses on dataset-specific adaptation under simulated two-dimensional limited-angle acquisition. Further validation with measured projections and volumetric data, including assessment of diagnostically relevant structures, is needed to establish clinical applicability.

\section{Conclusion}
We introduce LPO-FP, a framework for adapting pretrained diffusion reconstruction models without paired post-training targets. Forward-process denoising scores enable listwise learning from completed reconstruction candidates, complemented by adaptive reference regularization and reward-based candidate selection. Across three datasets under simulated limited-angle acquisition, the complete framework improves both unconditional and measurement-conditioned backbones.
Matched-budget comparisons show that post-training provides benefits beyond inference-time selection, while the ablations support the utility of informative candidate--reward correspondence and TAP-CT-controlled regularization.
These results demonstrate the feasibility of using reconstruction-derived feedback for dataset-specific adaptation of diffusion reconstruction models.

\section{Acknowledgments}
This work was supported by the National Natural Science Foundation of China (No. 62501415), the Natural Science Foundation of the Jiangsu Higher Education Institutions of China (No. 24KJD310001).

%% reference
\bibliographystyle{elsarticle-harv} 
\bibliography{ref}

\onecolumn
\appendix
\setcounter{table}{0}
\section{Confidence intervals for mean reconstruction metrics}
\label{app:mean_metric_ci}

\begin{table}[H]
\centering
\caption{Patient-level bootstrap 95\% confidence intervals for mean reconstruction quality metrics across three datasets. Intervals are estimated using 20{,}000 patient-level bootstrap resamples and describe individual method means, rather than differences between methods.}
\label{tab:mean_metric_ci}

\scriptsize
\renewcommand{\arraystretch}{1.10}
\setlength{\tabcolsep}{3pt}

\begin{tabular*}{\textwidth}{
    @{\extracolsep{\fill}}lccccc@{}
}
\toprule
Method & PSNR (dB) $\uparrow$ & SSIM $\uparrow$ & MAE $\downarrow$ & LPIPS $\downarrow$ & HFEN $\downarrow$ \\
\midrule
\multicolumn{6}{@{}l}{\textit{CT-RATE}} \\

FBP& [11.14, 11.68] & [0.3868, 0.4299] & [0.2205, 0.2369] & [0.4182, 0.4380] & [0.7428, 0.7571] \\

ADMM-TV & [21.82, 22.81] & [0.6972, 0.7240] & [0.0436, 0.0504] & [0.2380, 0.2565] & [0.7344, 0.7488] \\

FBPConvNet & [30.20, 31.30] & [0.8981, 0.9134] & [0.0138, 0.0157] & [0.0407, 0.0525] & [0.3562, 0.4068] \\

DDS & [28.10, 29.22] & [0.8811, 0.8953] & [0.0152, 0.0173] & [0.0324, 0.0386] & [0.5101, 0.5634] \\

DOLCE & [29.73, 30.61] & [0.9105, 0.9213] & [0.0129, 0.0143] & [0.0358, 0.0439] & [0.4038, 0.4559] \\

GR-DDPO (DDS) & [28.09, 29.19] & [0.8800, 0.8943] & [0.0153, 0.0174] & [0.0329, 0.0391] & [0.5113, 0.5641] \\

GR-DDPO (DOLCE) & [29.68, 30.59] & [0.9104, 0.9214] & [0.0129, 0.0144] & [0.0357, 0.0439] & [0.4055, 0.4576] \\

LPO-FP w/o Best-of-$G$ (DDS) & [29.18, 30.60] & [0.9026, 0.9171] & [0.0130, 0.0150] & [0.0277, 0.0338] & [0.4393, 0.5065] \\

LPO-FP w/o Best-of-$G$ (DOLCE) & [30.57, 31.59] & [0.9151, 0.9265] & [0.0121, 0.0136] & [0.0341, 0.0422] & [0.3673, 0.4208] \\

LPO-FP (DDS) & [31.18, 32.38] & [0.9173, 0.9298] & [0.0114, 0.0131] & [0.0249, 0.0309] & [0.3446, 0.3921] \\

LPO-FP (DOLCE) & [31.03, 32.09] & [0.9180, 0.9291] & [0.0118, 0.0133] & [0.0337, 0.0417] & [0.3454, 0.3991] \\

Supervised post-training (DDS) & [28.51, 29.68] & [0.8892, 0.9032] & [0.0145, 0.0165] & [0.0304, 0.0365] & [0.4836, 0.5377] \\

Supervised post-training (DOLCE) & [30.61, 31.58] & [0.9126, 0.9234] & [0.0123, 0.0138] & [0.0348, 0.0433] & [0.3662, 0.4157] \\
\midrule

\multicolumn{6}{@{}l}{\textit{LIDC-IDRI}} \\

FBP & [12.06, 12.49] & [0.3966, 0.4272] & [0.1974, 0.2103] & [0.4184, 0.4298] & [0.7437, 0.7553] \\

ADMM-TV & [20.35, 20.64] & [0.6291, 0.6481] & [0.0601, 0.0628] & [0.2768, 0.2939] & [0.7350, 0.7495] \\

FBPConvNet & [26.74, 27.62] & [0.8463, 0.8670] & [0.0213, 0.0244] & [0.0576, 0.0715] & [0.4636, 0.4939] \\

DDS & [25.69, 26.41] & [0.8211, 0.8376] & [0.0230, 0.0254] & [0.0511, 0.0603] & [0.5928, 0.6348] \\

DOLCE & [27.56, 28.28] & [0.8729, 0.8864] & [0.0180, 0.0198] & [0.0531, 0.0628] & [0.4724, 0.5049] \\

GR-DDPO (DDS) & [25.68, 26.39] & [0.8202, 0.8366] & [0.0231, 0.0254] & [0.0516, 0.0608] & [0.5941, 0.6360] \\

GR-DDPO (DOLCE) & [27.54, 28.24] & [0.8724, 0.8861] & [0.0180, 0.0198] & [0.0531, 0.0629] & [0.4734, 0.5052] \\

LPO-FP w/o Best-of-$G$ (DDS) & [26.72, 27.53] & [0.8498, 0.8655] & [0.0197, 0.0220] & [0.0456, 0.0539] & [0.5285, 0.5751] \\

LPO-FP w/o Best-of-$G$ (DOLCE) & [27.95, 28.61] & [0.8760, 0.8897] & [0.0173, 0.0191] & [0.0511, 0.0608] & [0.4592, 0.4908] \\

LPO-FP (DDS) & [27.58, 28.37] & [0.8598, 0.8747] & [0.0184, 0.0204] & [0.0428, 0.0507] & [0.4840, 0.5266] \\

LPO-FP (DOLCE) & [28.29, 29.00] & [0.8794, 0.8932] & [0.0169, 0.0187] & [0.0503, 0.0599] & [0.4417, 0.4777] \\

Supervised post-training (DDS) & [25.94, 26.66] & [0.8285, 0.8444] & [0.0223, 0.0246] & [0.0501, 0.0586] & [0.5739, 0.6146] \\

Supervised post-training (DOLCE) & [28.01, 28.68] & [0.8740, 0.8875] & [0.0175, 0.0193] & [0.0526, 0.0623] & [0.4524, 0.4844] \\
\midrule

\multicolumn{6}{@{}l}{\textit{NSCLC-Radiomics}} \\

FBP & [10.12, 10.47] & [0.2153, 0.2407] & [0.2726, 0.2846] & [0.4869, 0.4978] & [0.7632, 0.7694] \\

ADMM-TV & [21.74, 22.09] & [0.6635, 0.6781] & [0.0430, 0.0455] & [0.2448, 0.2547] & [0.7594, 0.7678] \\

FBPConvNet & [27.69, 28.29] & [0.8464, 0.8567] & [0.0165, 0.0177] & [0.0539, 0.0604] & [0.4976, 0.5280] \\

DDS & [25.65, 26.23] & [0.8130, 0.8236] & [0.0200, 0.0214] & [0.0540, 0.0602] & [0.6812, 0.7083] \\

DOLCE & [28.24, 28.79] & [0.8616, 0.8725] & [0.0149, 0.0159] & [0.0464, 0.0509] & [0.4895, 0.5168] \\

GR-DDPO (DDS) & [25.65, 26.23] & [0.8122, 0.8229] & [0.0200, 0.0215] & [0.0547, 0.0609] & [0.6807, 0.7072] \\

GR-DDPO (DOLCE) & [28.20, 28.77] & [0.8606, 0.8717] & [0.0150, 0.0160] & [0.0464, 0.0511] & [0.4913, 0.5200] \\

LPO-FP w/o Best-of-$G$ (DDS) & [26.48, 27.21] & [0.8282, 0.8408] & [0.0176, 0.0192] & [0.0520, 0.0594] & [0.6151, 0.6521] \\

LPO-FP w/o Best-of-$G$ (DOLCE) & [28.68, 29.27] & [0.8644, 0.8757] & [0.0142, 0.0152] & [0.0455, 0.0501] & [0.4723, 0.5026] \\

LPO-FP (DDS) & [27.19, 27.88] & [0.8395, 0.8501] & [0.0165, 0.0178] & [0.0508, 0.0574] & [0.5804, 0.6115] \\

LPO-FP (DOLCE) & [28.90, 29.52] & [0.8668, 0.8779] & [0.0139, 0.0150] & [0.0450, 0.0497] & [0.4605, 0.4904] \\

Supervised post-training (DDS) & [25.90, 26.50] & [0.8176, 0.8286] & [0.0194, 0.0208] & [0.0531, 0.0593] & [0.6596, 0.6872] \\

Supervised post-training (DOLCE) & [28.69, 29.27] & [0.8615, 0.8724] & [0.0144, 0.0153] & [0.0466, 0.0511] & [0.4707, 0.4972] \\
\bottomrule
\end{tabular*}

\par\smallskip
\begin{minipage}{\textwidth}
\footnotesize
\raggedright
Each entry reports the lower and upper bounds of the 95\% confidence interval for the corresponding mean metric. Higher PSNR and SSIM and lower MAE, LPIPS, and HFEN indicate better reconstruction quality.
\end{minipage}
\end{table}

\section{Post-training gains under a matched candidate budget}
\label{app:posttraining_selection}
\begin{table}[H]
\centering
\begin{minipage}{0.65\linewidth}
\centering
\caption{Patient-level paired PSNR gains from post-training under the same Best-of-8 candidate budget.}

\small
\renewcommand{\arraystretch}{1.15}
\setlength{\tabcolsep}{5pt}

\begin{tabular*}{\linewidth}{@{\extracolsep{\fill}}lcc@{}}
\toprule
Backbone & Mean $\Delta$PSNR (dB) & 95\% CI (dB) \\
\midrule

\multicolumn{3}{@{}l}{\textit{CT-RATE}} \\
DDS   & $+0.859$ & $[0.618,\;1.098]$ \\
DOLCE & $+0.922$ & $[0.739,\;1.109]$ \\
\midrule

\multicolumn{3}{@{}l}{\textit{LIDC-IDRI}} \\
DDS   & $+0.961$ & $[0.795,\;1.120]$ \\
DOLCE & $+0.383$ & $[0.232,\;0.533]$ \\
\midrule

\multicolumn{3}{@{}l}{\textit{NSCLC-Radiomics}} \\
DDS   & $+0.815$ & $[0.630,\;1.010]$ \\
DOLCE & $+0.424$ & $[0.324,\;0.520]$ \\
\bottomrule
\end{tabular*}
\label{tab:posttraining_psnr_ci}
\par\smallskip
\footnotesize\raggedright
Differences are computed as complete LPO-FP minus the pretrained backbone with Best-of-$G$ ($G=8$ for both); positive values indicate improvement. CIs are 95\% percentile patient-bootstrap intervals without multiplicity adjustment, conditional on the fixed models and candidate pools.\par
\end{minipage}
\end{table}

\end{document}